\pdfoutput=1
\documentclass[10pt]{article}
\usepackage{enumerate}
\usepackage[OT1]{fontenc}
\usepackage{amsmath,amssymb}
\usepackage[round,semicolon]{natbib}
\usepackage[dvipsnames,table]{xcolor}
\usepackage{geometry}
\usepackage{booktabs}
\usepackage{makecell} 
\usepackage{multirow}
\usepackage{graphicx}

\usepackage{dsfont}
\usepackage{pgfplots}
\usepackage{smile_new}
\usepackage{multirow}
\usepackage{rotating}
\usepackage{enumerate}
\usepackage{esvect}
\usepackage{tikz}
\usetikzlibrary{patterns}
\usetikzlibrary{arrows}
\usepackage{hyperref}
\definecolor{mydarkblue}{rgb}{0,0.08,0.45}
\hypersetup{
	colorlinks=true,
	linkcolor=mydarkblue,
	urlcolor=magenta,
	citecolor=mydarkblue,
}
\usepackage{algorithm}
\usepackage{algorithmic}
\usepackage[most,skins]{tcolorbox}

\usepackage{enumitem}
\usepackage{acronym}
\acrodef{rl}[RL]{Reinforcement Learning}
\acrodef{rlvr}[RLVR]{Reinforcement Learning with Verifiable Rewards}
\acrodef{llm}[LLM]{Large Language Model}
\acrodef{sft}[SFT]{Supervised Fine-Tuning}
\acrodef{grpo}[GRPO]{Group Relative Policy Optimization}
\newcommand{\blue}[1]{\textcolor{blue}{#1}}

\usepackage[most,skins]{tcolorbox}
\definecolor{rliableolive}{HTML}{BBCC33}
\definecolor{rliableblue}{HTML}{77AADD}
\definecolor{rliablered}{HTML}{EE8866}
\definecolor{LightCyan}{rgb}{0.88,1,1}
\definecolor{darkblue}{HTML}{2878D9}
\definecolor{navyblue}{HTML}{0000FF}
\usepackage{mathtools}

\acrodef{sft}[SFT]{Supervised Fine-Tuning}
\acrodef{rl}[RL]{Reinforcement Learning}
\acrodef{rft}[RFT]{Rejection Fine-Tuning}
\acrodef{ood}[OOD]{out-of-distribution}
\acrodef{llm}[LLM]{Large Language Model}
\acrodef{rlvr}[RLVR]{Reinforcement Learning with Verifiable Rewards}
\acrodef{grpo}[GRPO]{Group Relative Policy Optimization}
\acrodef{ppo}[PPO]{Proximal Policy Optimization}

\theoremstyle{plain}

\newcommand{\A}{\mathcal A}
\newcommand{\C}{\mathcal C}
\renewcommand{\B}{\mathcal B}

\newcommand{\KL}{\operatorname{KL}}

\newcommand{\clip}{\textrm{clip}}
\newcommand{\std}{\textrm{std}}
\newcommand{\mean}{\textrm{mean}}

\newcommand{\DeltaK}{\Delta_{K}}

\newcommand{\whatJ}{\widehat{J}}
\newcommand{\stopgrad}{\textrm{stopgrad}}
\theoremstyle{plain}
\DeclareMathOperator*{\softmax}{softmax}

\newcommand{\ouralg}{\textsc{$\beta$-Bregman Policy Optimization}}
\newcommand{\ouralgac}{\textsc{$\beta$BPO}}
\newcommand{\Jtab}{J}
\newcommand{\dtrain}{\calD}
\newcommand{\dtest}{\mathcal D_{\mathrm{test}}}
\newcommand{\Ptheta}{P_\theta}
\newcommand{\indic}{\mathbbm{1}}
\newcommand{\oneK}{\mathbf{1}_K}
\newcommand{\lambdaKL}{\lambda_{\mathrm{KL}}}
\newcommand{\pibpath}{\pi_\beta}
\newcommand{\Sbeta}{\mathcal S_\beta}
\newcommand{\gbeta}{g_\beta}
\newcommand{\fbeta}{f_\beta}

\usepackage{mathrsfs}

\usepackage[protrusion=false,expansion=true]{microtype}
\usepackage{bbm}

\usepackage{makecell}
\usepackage{float}        % [H]
\usepackage{tabularx}     % tabularx 环境
\usepackage{multirow}
\usepackage{cleveref}
\usepackage{subcaption}
\usepackage{xurl}

\crefname{lemma}{lemma}{lemmas}
\Crefname{lemma}{Lemma}{Lemmas}
\crefname{definition}{definition}{definitions}
\Crefname{definition}{Definition}{Definitions}
\title{Diversity-Preserving RLVR via Information Projection}
\author{Yunlong Hou\textsuperscript{1,$\ast$,$\dagger$}\quad
Xintian Pan\textsuperscript{2,$\ast$}\quad
Fengzhuo Zhang\textsuperscript{2,$\ast$}\quad
\\ 
Jiachun Pan\textsuperscript{1}\quad 
Zhichao Hou\textsuperscript{3}\quad 
Dirk Bergemann\textsuperscript{2}\quad 
Zhuoran Yang\textsuperscript{2,4}\\
\textsuperscript{1}National University of Singapore\quad
\textsuperscript{2}Yale University \\
\textsuperscript{3}North Carolina State University \quad
\textsuperscript{4}Cisco Foundation AI
}
\date{}
\begin{document}
\maketitle
\renewcommand\thefootnote{}\footnotetext{$\ast$ Equal contribution, alphabetic order. $\dagger$ Project Lead.}\footnotetext{Email: Corresponding to \texttt{yhou@u.nus.edu}}

\begin{abstract}
Reinforcement Learning with Verifiable Rewards (RLVR), exemplified by Group Relative Policy Optimization (GRPO), is widely used for post-training of modern generative models.
Although GRPO improves reasoning accuracy, it can also over-sharpen model output distributions, suppressing alternative correct responses and reducing solution diversity.
We mitigate this issue through information projection, seeking the policy that best preserves the response diversity of the base model at a target expected reward. 
Divergence from the base policy serves as a proxy for diversity loss.
To this end, we propose $\beta$-Bregman Policy Optimization (\ouralgac{}), a family of representation-based policy updates derived from information-projection dynamics under $\beta$-Bregman divergences.
In a tabular model, we characterize the resulting projection flow and prove that it minimizes the corresponding divergence from the base policy at every attained reward level.
Experiments on the Hyper-Grid task and and HypoSpace benchmark illustrate that \ouralgac{} attains a reward-maximizing policy while preserving diversity among high-reward actions.
Extensive experiments on mathematical reasoning further show that \ouralgac{} maintains competitive Pass@1 while improving Pass@$k$ at large sampling budgets, and achieves the $\KL$-divergence-accuracy Pareto frontier, supporting information projection as a principled framework for mitigating over-sharpening during RLVR.
\end{abstract}

\section{Introduction}
\ac{rlvr} has become a standard post-training method for generative models following the success of DeepSeek-R1~\citep{Guo_2025}, using verifiable rewards from ground-truth answers. Growing evidence suggests that its benefits primarily arise from sharpening behaviors already present in the base model~\citep{yue2025does,huang2025selfimprovement,wu2026invisibleleashrlvrescape}. Such sharpening is beneficial to a degree, since improving $\pass@1$ requires increasing the total probability assigned to correct responses~\citep{huang2025selfimprovement,he2025rewarding}.

However, this sharpening effect is not always desired. Specifically, the verifier adopted by policy optimization algorithms like GRPO assigns the reward to distinct correct responses and provides \emph{no preference} among the correct alternatives, and the sharpening effect can amplify the existing probability differences among the correct ones.
In particular, \citet{yue2025does} observe that the models trained via~\ac{grpo} show a compromised $\pass@k$ compared to the base model when $k$ is large, indicating a decreased diversity or coverage over the correct responses.
This {over-sharpening} effect is harmful to the output diversity~\citep{fan2026sharpening}, and raises a question: \emph{Can \ac{rlvr} improve accuracy without unnecessarily concentrating probability among equally correct responses?}

We approach this question through information projection~\citep{bregman1967,censor1981iterative}, and investigate the algorithm design that yields policy updates that can lead to the minimum-divergence policies at every targeted reward.
Specifically, our contributions are three-fold: we \textbf{firstly} show that the canonical \ac{grpo} algorithm fails to achieve the information projection of $\KL$-divergence by analyzing its gradient flow. Specifically, under the binary reward and single-context tabular model, we show that the $\KL$ information projection will maintain the conditional distribution over the actions within each reward set. However, the softmax policy trained via \ac{grpo} will amplify the probability differences among equally correct responses. Thus, it fails to preserve the conditional distributions within the correct action set, yielding a less diverse policy.
    
\begin{figure}[t]
    \centering
    \includegraphics[width=0.9\linewidth]{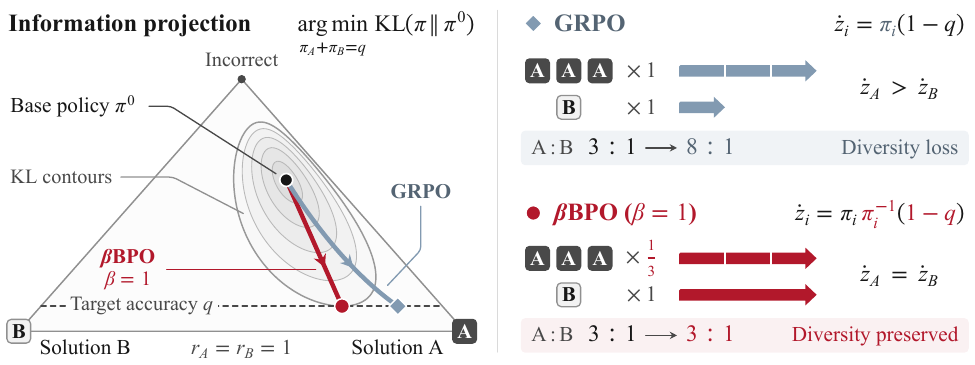}
    \caption{A diagram of \ouralgac{} with $\beta=1$ under the single-context tabular model (see Section~\ref{sec:rlvr_IP}) at matched accuracy. Under the population projection flow, GRPO gives the more frequent solution A a larger logit update, increasing the A-to-B probability ratio. In contrast, \ouralgac{} with $\beta=1$ cancels the frequency factor and preserves the original $3:1$ ratio, minimizing the KL-divergence from the base policy at every attained  expected reward level. Algorithm~\ref{alg:RepbetaPO} and~\ref{alg:betaBPO} give the full description of the representation-based update for general $\beta$.
    }
    \label{fig:diagram}
\end{figure}

To overcome this flaw of \ac{grpo}, we \textbf{further} propose a family of representation-based policy optimization algorithms, $\beta$-Bregman Policy Optimization (\ouralgac{}), demonstrated in Figure~\ref{fig:diagram}, inspired by the information-projection dynamics under $\beta$-Bregman divergences~\citep{bregman1967,censor1981iterative}.
Under the single-context tabular model, we show that 
the exact projection flow minimizes the chosen divergence at every attained reward level, preserving the diversity of correct responses. Moreover, we show the updates of \ouralgac{} follow an empirical projection flow, which is proven to converge to the exact projection flow as the group size $G$ increases with diminishing step size $\eta$.  

\textbf{Finally}, extensive experiments on the Hyper-grid model and \ac{llm} post-training are conducted to corroborate the efficacy of \ouralgac{}.
The Hyper-grid model~\citep{sinha2026expected} offers exact characterizations of the trained policy, where \ouralgac{} manages to achieve nearly optimal expected reward with diverse high-reward actions and minimum divergence during training.
For \ac{llm} post-training, we implement \ouralgac{} with Qwen2.5-Math-1.5B~\citep{yang2024qwen25mathtechnicalreportmathematical}, Qwen3-4B and Qwen3-8B models~\citep{yang2025qwen3technicalreport} on MATH~\citep{hendrycks2021measuring} and DAPO~\citep{yu2025dapo} datasets. 
The results show that \ouralgac{} yields improved diversity measured by $\pass@k$, with up to a $6.5\%$ increment on $\pass@512$ with Qwen3-8B. It also achieves the $\KL$-divergence--accuracy Pareto frontier, which corroborates our theoretical findings.
Lastly, we illustrate that \ouralgac{} can be integrated with the existing cross-query optimization methods like MaxRL~\citep{tajwar2026maximum}, yielding further diversity improvement.

\section{Related Works}\label{app:relatedworks}
\subsection{Reinforcement Learning Yields Strong Reasoning Ability}\label{app:relatedworks1}
Reinforcement Learning, especially \ac{rlvr}, has emerged as a powerful paradigm for post-training \acp{llm} with strong reasoning capabilities \citep{openai2026openaio1card,Guo_2025,kimiteam2025kimik15scalingreinforcement,yang2025qwen3technicalreport,yu2025dapo} since the release of the open recipe of GRPO, a critic-free policy optimization algorithm~\citep{Guo_2025}.
\citet{zeng2025simplerl} and \citet{hu2025openreasoner} provide reproducible \ac{rl} for several family of base models.
Many variants of GRPO have appeared to improve the vanilla GRPO algorithm: DAPO~\citep{yu2025dapo} improves clipping and sampling, whereas Dr. GRPO~\citep{liu2025understanding} removes length biases and standard deviation reweighting from policy optimization. Followup works \citep{zheng2025group,minimax2025minimaxm1,qi2026rethinkingtrustregionllm} introduce sequence-level importance ratios, importance-weighting clipping, and divergence-based constraints, respectively.
These algorithms are primarily designed to stabilize RL training, for example by modifying trust-region approximations, importance weighting, clipping mechanisms, or strategies for mitigating off-policy staleness. \citet{ren2026rethinking,hou2026rethinking} show that with proper optimization budget, training data and model capacity, \ac{sft} can also yield strong generalization reasoning ability. In contrast, our work focuses on the diversity of RLVR.

\subsection{RL training sharpens distribution}\label{app:relatedworks2}
Although RLVR significantly improves the reasoning performance of LLMs, recent studies suggest that these gains primarily arise from reshaping the output distribution of the model rather than learning fundamentally new behaviors~\citep{huang2025selfimprovement,yue2025does,wu2026invisibleleashrlvrescape}. 
\citet{huang2025selfimprovement} formalizes sharpening as concentrating probability on high-quality responses, hence reducing inference-time computation through self-improvement.
\citet{yu2025dapo} finds that RLVR improves $\pass@1$ but can compromise base models at large $k$, indicating improved sampling efficiency without consistently broader responses coverage.
\citet{wu2026invisibleleashrlvrescape} further observes that answer-level diversity can decline even when token-level entropy increases.
As the sharpening effect generally reduces the diversity or coverage of the base model, our work adopts the base model as the reference model when measuring the diversity via the divergences.

\subsection{Maintaining the diversity during RL training}\label{app:relatedworks3}

In order to mitigate the sharpening effect, recent studies propose many approaches, for instance ${\pass@k}$-aware advantage estimation~\citep{chen2025passktrainingadaptivelybalancing}, trajectory reweighting~\citep{zhu2025the,tajwar2026maximum}, exploration-based objectives~\citep{tuyls2026representationbasedexplorationlanguagemodels}, and inverse-probability correction for outcome-level mode collapse~\citep{sinha2026expected}. 
These approaches encourage the model carry out more exploration during training or put more emphasis on the hard queries.
Our work instead proposes a principled representation-based information-projection inspired advantage computation and trajectory reweighting scheme that aim to preserve the response diversity existed in the base model, while improving the expected reward.
\section{Preliminaries}\label{sec:prelim}

\textbf{Reinforcement Learning with Verifiable Rewards}
\ac{rlvr} is widely adopted to enhance the reasoning ability of \acp{llm}~\citep{shao2024deepseekmathpushinglimitsmathematical,Guo_2025}. It optimizes the LLM parameters to maximize the expected reward of the generated responses. 
Let $\calX$ be the alphabet and $\calX^*$ be the set of all sequences whose elements are in $\calX$.
Given an input query $x\in\calX^*$, an LLM $\pi_\theta : \calX^*\rightarrow\Delta(\calX)$, parameterized by ${\theta\in\bbR^{d_\theta}}$, generates a response $y\in\calX^*$ auto-regressively.
Specifically, ${y_s}$ is sampled from $\pi_\theta(\cdot\mid x,{y_{<s}})$ where ${y_{<s}}={(y_{s'})_{s'<s}}$ denotes the previous generated tokens. For a whole response $y$, we also say $y$ is sampled from ${\Ptheta}(\cdot\mid x)$ with the induced full-response distribution $P_\theta(y\mid x)=\prod_{s=1}^{|y|}\pi_\theta(y_s\mid x,y_{<s})$.
The reward of the query-response pair $(x,y)$ is denoted as $r(x,y)= \phi(x,y) \in\bbR$, which is given by a verifier $\phi:\calX^*\times \calX^*\to \bbR$. The goal of \ac{rlvr} is to learn a policy that maximizes the expected reward:
% \begin{align}
    ${J}(\theta) = \mathbb{E}_{x\sim {\dtrain}}\big[\mathbb{E}_{y \sim {\Ptheta}(\cdot\mid x)}[r(x,y)]\big].$
% \end{align}
where ${\dtrain}$ is the curated query prompt set, and $x\sim {\dtrain}$ denotes the uniform sampling on ${\dtrain}$. 
To effectively optimize the expected reward ${J}(\theta)$, GRPO~\citep{shao2024deepseekmathpushinglimitsmathematical,Guo_2025} iteratively optimizes a surrogate expected reward, starting from the base model $\pi_{\theta_0}$. Concretely, for the $t$-th iteration of GRPO, the parameter ${\theta_{t+1}}$ is optimized according to the gradient of the following surrogate expected reward
\begin{align}
    {J_t}(\theta)
    =
    \mathbb{E}_{x ,\{{y_{t,g}}\}_{g=1}^G}
    \bigg[
        \frac{1}{G}
        \sum_{g=1}^{G}
        \frac{1}{|{y_{t,g}}|}
        \sum_{{s}=1}^{|{y_{t,g}}|}
        \min\Big(
            {w_{t,g,s}(\theta)}{\widehat A_{t,g}},
            \clip\left({w_{t,g,s}(\theta)}, 1-{\varepsilon}, 1+{\varepsilon}\right){\widehat A_{t,g}}
        \Big)
    \bigg],
\end{align}
% \vspace{-2em}
where the expectation is taken with $x \sim {\dtrain}$ and $\{{y_{t,g}}\}_{g=1}^G\iid P_{\theta_t}(\cdot\mid x)$.
In the expression, $|y|$ denotes the length of the response $y$, $\clip({w},{1-\varepsilon},{1+\varepsilon})=\min\{\max\{{w},{1-\varepsilon}\},{1+\varepsilon}\}$ is the clip function used to control the parameter update. The importance ratio of ${y_{t,g,s}}$ is defined as ${w_{t,g,s}(\theta)}=\pi_\theta({y_{t,g,s}}\mid x,{y_{t,g,<s}})/\pi_{{\theta_t}}({y_{t,g,s}}\mid x,{y_{t,g,<s}})$
and ${\widehat A_{t,g}= (r_{t,g}-\bar{r}_t)/\std(\{r_{t,g'}\}_{g'=1}^G)}$ is the normalized advantage of response ${y_{t,g}}$ where ${r_{t,g}}= r(x,{y_{t,g}})$,
\begin{align}
    {\bar r_t}=\mean(\{{r_{t,g}}\}_{g=1}^G) = \frac{\sum_g {r_{t,g}}}{G}
    \quad\mbox{and}\quad
    \std(\{{r_{t,g}}\}_{g=1}^G) = \sqrt{\frac{\sum_g({r_{t,g}}-{\bar r_t})^2}{G}}.
\end{align}
% \vspace{-1em}
We set ${\widehat A_{t,g}}=0$ when the standard deviation is zero.
A close variant of GRPO, Dr.~GRPO~\citep{liu2025understanding}, removes the length normalization $|{y_{t,g}}|^{-1}$ and the standard deviation $ \std(\{{r_{t,g}}\}_{{g}=1}^G)$ in the advantage $\widehat{A}_{t,g}$, to keep the unbiasedness and to improve the token efficiency. More related works are in Appendix~\ref{app:relatedworks}.

\noindent
\textbf{The Sharpening Effect} 
\ac{rlvr}, for instance through GRPO~\citep{Guo_2025}, biases the output distribution toward high-reward responses and typically reduces the policy entropy. 
This tendency is often termed the \emph{sharpening effect}~\citep{huang2025selfimprovement,fan2026sharpening}. A moderate sharpening effect is desirable, as it increases the probability of sampling correct responses and consequently improves 
the accuracy. However, the \emph{over-sharpening} effect has been observed, i.e., the sampling probabilities of some correct responses get decreased after update~\citep{fan2026sharpening}. Specifically, \citet{yue2025does} find that $\pass@k(\calD)$ decreases after \ac{rlvr} training compared to the base model when $K$ is large (e.g., $k=1024$ for math tasks), where
\begin{align}
{\pass@k(\dtest)}
=
    \mathbb{E}_{x\sim{\dtest}}
    \Big[
    \mathbb{E}_{{\{y^{(m)}\}_{m=1}^k}
    \overset{\mathrm{i.i.d.}}{\sim}
    {\Ptheta(\cdot\mid x)}}
    \Big[
    \max_{{m\in[k]}} r(x,{y^{(m)}})
    \Big]
    \Big],
\end{align}
for a given ${k}\in\bbN$, a test prompts ${\dtest}$ and binary rewards ${r(x,y)\in\{0,1\}}$.
To interpret, the policy becomes concentrated and homogeneous responses are sampled during evaluation, which reduces exploration over the candidate responses. As a result, some problems that can be solved by the base model become unsolved even with a large number of independent attempts by the trained model.

\noindent
\textbf{Information Projection}
We introduce the notions of \emph{$\rmD$-projection} and \emph{information projection}, which define the policy that has the minimum divergence within an admissible set. We will adopt this notion to characterize the trained policy in the following sections.
\begin{definition}[$\rmD$-projection/Information projection~\citep{bregman1967,censor1981iterative}]
Let $\mathcal{P}$ denote a space of probability distributions, let
$\calM \subseteq \mathcal{P}$ be an admissible set, and let
$\rmD : \mathcal{P} \times \mathcal{P} \to \mathbb{R}_{+} \cup \{+\infty\}$
be a divergence measure. Given a reference distribution $Q \in \mathcal{P}$,
the $\rmD$-projection of $Q$ onto $\calM$ with respect to $\rmD$ is
defined as
$
\Pi_{\calM}^{\rmD}(Q)
\in
\argmin_{P \in \calM} \rmD(P \| Q).
$
In particular, when $\rmD(\cdot\|\cdot)=\KL(\cdot\|\cdot)$, it is called the information projection.
\end{definition}
When $\rmD(\cdot\|\cdot)$ is clear from the context, we use ``information projection'' to refer to either projection. We further introduce $\beta$-Bregman divergence, which generalizes the $\KL$-divergence.
\begin{definition}[$\beta$-Bregman divergence~\citep{bregman1967}]\label{def:betaBreg}
 Define the convex potential function
  $\Phi_\beta(\pi)
  =\sum_{i=1}^K\pi_i^\beta/[\beta(\beta-1)].$
where ${\beta\in\bbR\setminus\{0,1\}}$.
The associated $\beta$-Bregman divergence is
\begin{align}\label{eq:beta-divergence}
  \rmD_\beta(\pi\|\pi^\prime)=\Phi_\beta(\pi)-\Phi_\beta(\pi^\prime)
    -\nabla\Phi_\beta(\pi^\prime)^\top(\pi-\pi^\prime)
\end{align}
\end{definition}
The $\beta$-Bregman divergence can be extended to $\beta\in\{0,1\}$.
In the limit $\beta \to 1$, when $\pi$ and $\pi^\prime$ are probability distributions, 
$
    \rmD_\beta(\pi\|\pi^\prime)
    \to
    \KL(\pi\|\pi^\prime)=\rmD_1(\pi\|\pi^\prime).
$ 
Furthermore, when $\beta \to 0$, $\rmD_\beta(\pi\|\pi^\prime)$ converges to the Itakura-Saito divergence 
$
    \rmD_\beta(\pi\|\pi^\prime)
    \to
    \rmD_0(\pi\|\pi^\prime)=\sum_i (\pi_i/\pi_i^\prime)-\log (\pi_i/\pi_i^\prime)-1.
$ 
Lastly, when $\beta=2$, it is the squared Euclidean distance $\rmD_2(\pi\|\pi^\prime)=\| \pi-\pi^\prime\|^2/2.$
\section{RLVR with Information Projection Principle}\label{sec:rlvr_IP}

In this section, we aim to identify a policy that can achieve a targeted expected reward while demonstrating good response diversity.
We compare the diversity of the policies at a given expected reward level. Specifically,
given a target expected reward $u\in\bbR$, we define the \emph{admissible policy set}
% \begin{align}
    $\calM_u=\{\pi\in{\DeltaK}: {\Jtab}(\pi)=u\}.$
% \end{align}
We also write $\calM_{\ge u}=\{\pi\in\DeltaK:\Jtab(\pi)\ge u\}$.
Among all policies attaining the same expected reward $u$, we ask 
\emph{which policy can achieve a good ``diversity''?}

Given that the sharpening effect concentrates the probability mass on a subset of responses,
the base model $\pi^0$ can serve as a reference policy. We adopt the divergence between a policy $\pi$ and the base model, $\rmD({\pi}\|\pi^0)$, as a proxy measure of the diversity of $\pi$. 
We avoid the forward divergence $\rmD(\pi^0\|\pi)$ because its mode-covering behavior~\citep{chen2026retaining} encourages retaining mass on low-reward responses to which $\pi^0$ assigns non-negligible probability.
The problem becomes
\begin{center}
    \emph{Which policy $\pi\in\calM_u$ achieves the minimum divergence $\rmD({\pi}\|\pi^0)$ from the initial base policy $\pi^0$?}
\end{center}
This is precisely the \emph{information projection} problem on the admissible policy set $\calM_u$~\citep{bregman1967,censor1981iterative}.
In the following, we show that \ac{grpo} fails to achieve the information projection under the \emph{single-context tabular model} with the softmax policy. 
This model aligns with the commonly used outcome-reward setup and is widely used in the literature~\citep{mei2020on,lazic2026toseetheunseen,sinha2026expected}.

\noindent
\textbf{Single-Context Tabular Model}
Let ${\calA=[K]}$ be a finite action set, where ${\mathbf e_i\in\bbR^K}$ denotes the one-hot vector with the $i$-th coordinate being $1$ and others being $0$.
{For each action $i\in\calA$, $\mathbf e_i$ denotes its standard-basis feature vector.}
A policy $\pi$ is a vector on the probability simplex ${\DeltaK}=\big\{\pi\in\bbR_+^K:\sum_{i=1}^K \pi_i=1\big\}.$ 
Each action $i$ is also associated with a reward $r_i\in\bbR$ which is assumed to be deterministic. The expected reward objective for a given policy $\pi$ is ${\Jtab}(\pi)=\sum_{i\in[K]} \pi_i r_i.$
We start training from a pretrained or base policy
$\pi^0$, where $\pi_i^0>0$ for every action $i\in[K]$.
We follow the usual tabular softmax parameterization of the policy, i.e., 
each action $i$ is associated with a logit $z_i\in\bbR$ and the softmax policy is a distribution parameterized by the logits $z\in\bbR^K$:
$
  \pi_i(z)=\softmax(z)_i=e^{z_i}/{\sum_{j=1}^K e^{z_j}}.
$
For binary rewards, define the nonempty correct and incorrect action sets $\calC=\{i:r_i=1\}$ and $\calB=\{i:r_i=0\}$, respectively. {Assume that $\calC$ and $\calB$ are both nonempty.}
% We denote $m=|\C|$ and $n=|\B|$. 
Denote $q=\sum_{i\in\C}\pi_i$ as the cumulative probability of correct actions. 

We also define the \emph{conditional success and failure probabilities} as $\rho$ and $\sigma$ with
  $\rho_i=\pi_i/q$for $i\in\C$, and
  $\sigma_j=\pi_j/(1-q)$ for $j\in\B$, respectively.
We present the training dynamics for one iteration of GRPO on the single-context tabular model in Algorithm~\ref{alg:drgrpo-bandit}. 
For analytical clarity, we ignore the standard deviation, and we show in Lemma~\ref{lem:grpo-drgrpo-equivalence} that it induces the same policy trajectory, differing only by a reparameterization of time.

\begin{algorithm}[t]
\caption{GRPO for Single-Context Tabular Model}\label{alg:drgrpo-bandit}
\begin{algorithmic}[1]
\REQUIRE Logits $z_t\in\mathbb{R}^K$, {rewards $r=(r_i)_{i=1}^K$}, group size $G$, learning rate $\eta>0$.
% {PPO radius ${\varepsilon}\in(0,1)$}
\STATE Set $\pi_t=\softmax(z_t)$ and sample ${a_{t,1},\ldots,a_{t,G}}\overset{\mathrm{i.i.d.}}{\sim}\pi_t$.
\STATE Observe $r_{t,g}={r_{a_{t,g}}}$, compute ${\widehat b_t}=\mean(\{r_{t,g}\}_{g=1}^G)$ and  ${A_{t,g}}=r_{t,g}-{\widehat b_t}$.
\STATE Update $z_{t+1}=z_t+\eta\nabla_z\whatJ_t(z)|_{z=z_t}$ and set $\pi_{t+1}=\softmax(z_{t+1})$, where 
\begin{align}\label{equ:grpo_bandit_reward}
\whatJ_t(z)
=
\frac{1}{G}\sum_{g=1}^G
\min\left\{
	w_{t,g}(z){A_{t,g}},
	\clip(w_{t,g}(z),1-{\varepsilon},1+{\varepsilon}){A_{t,g}}
\right\},
\;\;
w_{t,g}(z)=\frac{\pi_{{a_{t,g}}}(z)}{{\pi_{t,a_{t,g}}}}.
\end{align}
\end{algorithmic}
\end{algorithm}

The KL-divergence between two discrete distributions is defined as
% \begin{equation}
  $\KL(\pi\|\pi^0)=\sum_{i:\pi_i>0}\pi_i\log(\pi_i/\pi_i^0),$
% \end{equation}
and $\KL({p}\|{q})=\KL(\Ber(p)\|\Ber(q)) $ for $p,q\in(0,1)$. Because the KL-divergence has been widely used in the \ac{rl} literature~\citep{schulman2015trust,ouyang2022training,shenfeld2026rls}, we put our emphasis on the KL-divergence in the following discussions.

\subsection{GRPO Fails to Achieve the KL Information Projection}
We focus on GRPO, a memory-efficient and widely adopted \ac{rlvr} method. We show that its policy trajectory generally differs from the KL information-projection path.
The analysis is carried out on the \emph{gradient flow} of GRPO:
$\dot z=\rmd z(\tau)/\rmd\tau=\E_{a\sim \pi(z)}\big[(r_a-{\Jtab}(\pi(z)))\nabla_z\log \pi_a(z)\big]=\xi(z),$
where we use $\tau$ to index the time of the flow and consider the binary reward case. We provide the detailed derivation of $\xi(z)$ in Appendix~\ref{app:grpo_gradient_flow}.
Denote initial accuracy $q_0=\pi^0(\C)$, and let $\rho^0,\sigma^0$ denote the conditional success and failure distributions of the base policy $\pi^0$.

In order to show GRPO is not a $\KL$ information projection, we firstly characterize the property that a $\KL$ information projection needs to satisfy.
\begin{proposition}[Information projection at matched accuracy]\label{prop:kl_chain}%[KL Chain Rule at Fixed Accuracy]
For every binary-reward policy {$\pi$ satisfying $q\in(0,1)$, $\pi_i=q\rho_i$ for $i\in\calC$, and $\pi_i=(1-q)\sigma_i$ for $i\in\calB$},
\begin{align}\label{eq:kl-chain-rule}
  \KL(\pi\|\pi^0)
  &=\KL(q\|q_0)
    +q\KL(\rho\|\rho^0)
    +(1-q)\KL(\sigma\|\sigma^0).
\end{align}
Consequently, for each fixed
$q\in(0,1)$, $\pi^{\KL,q}=\argmin_{{\pi\in\DeltaK:\,}\pi(\C)=q}\KL(\pi\|\pi^0)$
is unique and
\begin{align}\label{eq:kl-fixed-q-form}
  \pi_i^{\KL,q}=\frac{q}{q_0}\pi_i^0\quad\mbox{for }i\in\calC,
  \qquad
  \pi_j^{\KL,q}=\frac{1-q}{1-q_0}\pi_j^0\quad\mbox{for }j\in\calB.
\end{align}
\end{proposition}

The decomposition in~\eqref{eq:kl-chain-rule} indicates that for any policy $\pi\in\calM_q$, we have $\KL(\pi\|\pi^0)g\ge\KL(q\|q_0)$, and equality is obtained when the latter two terms are $0$, i.e., \eqref{eq:kl-fixed-q-form} is satisfied. In other words, as the expected reward increases, the projection \textit{only changes} the mass assigned to the two reward sets but \textit{preserves} the conditional probabilities within each set.
This property is desired as it maintains the correct response diversity of the base model.
We now turn to the updates of GRPO.
\begin{lemma}[GRPO over-sharpens]\label{lem:grpo_fails}
    Under the gradient flow of GRPO $\dot z=\xi(z)$ {with ${\pi(0)}=\pi^0$}, {write ${q(\tau)}=\sum_{n\in\calC}{\pi_n(\tau)}$}, and suppose {nondegenerate} binary rewards are used, if there exists a correct action pair $(i,j)$ with ${\pi_i(0)}>{\pi_j(0)}$, {then for every $\tau>0$},
    \begin{align}\label{eq:standard-rich-get-richer}
        \frac{d}{d{\tau}}\log\frac{{\pi_i}}{{\pi_j}}
            ={\dot z_i}-{\dot z_j}
            =\big(1-{q}\big)\big({\pi_i}-{\pi_j}\big)>0
            \quad\mbox{and}\quad
        \frac{{\pi_i(\tau)}}{{\pi_j(\tau)}}
        >
        \frac{{\pi_i(0)}}{{\pi_j(0)}}.
    \end{align}
    Furthermore, ${\pi(\tau)} \notin \argmin_{\pi\in \calM_{{\Jtab}({\pi(\tau)})}}\KL(\pi\|\pi^0).$
\end{lemma}
The first inequality in \eqref{eq:standard-rich-get-richer} shows that the larger correct-action probability receives the larger logit velocity, even though both actions are correct. This results in increased probability ratios.
We describe this phenomenon as ``rich-get-richer''.
Consequently, it yields a more concentrated policy even within the correct action set, and the conditional probabilities $\sigma^0$ and $\rho^0$ in~\eqref{eq:kl-fixed-q-form} are not retained.
Hence, the policy trained by GRPO is not an information projection.

\subsection{Our method: \ouralg{}} 
To mitigate the over-sharpening effect of GRPO characterized in Lemma~\ref{lem:grpo_fails}, we seek to balance the updates assigned to different responses. 
In this section, we consider \emph{$\beta$-Bregman divergence}, a generalization of $\KL$-divergence, as the geometry underlying the information projection.

\begin{algorithm}[t]
\caption{\ouralg{} (\ouralgac{})}
\label{alg:RepbetaPO}
\begin{algorithmic}[1]
\REQUIRE Prompt $x\in\calX^*$, current parameters $\theta_t$, group size $G$, verifier $\phi$, feature map $h:\calX^*\to\bbR^d$, and learning rate ${\eta}>0$.
\STATE Sample $\{y_{t,g}\}_{g=1}^G\overset{\mathrm{i.i.d.}}{\sim}{P_{\theta_t}}(\cdot\mid x)$ and set
${T_{t,g}}=|y_{t,g}|$.
\label{algline:iidsample}
\STATE Compute reward ${r_{t,g}}=\phi(x,y_{t,g})$ and representation
${h_{t,g}}=\stopgrad(h(y_{t,g}))$.
\label{algline:hiddenstate}
\STATE Invoke the subroutine $\{\tilA_{t,g}\}_{g=1}^G=\ouralgac{}$-$\textsc{Sub}\big(\{r_{g}\}_{g=1}^G,\{h_{g}\}_{g=1}^G\big)$.
\STATE Update ${\theta_{t+1}=\theta_t+{\eta}\nabla_\theta\whatJ_{\beta,t}(\theta)\big|_{\theta=\theta_t}}$ where
\begin{equation}
\whatJ_{\beta,t}(\theta)
=\frac1G\sum_{g=1}^G\sum_{{s}=1}^{{T_{t,g}}}
\min\Big\{
{w_{t,g,s}(\theta)}{\tilA_{t,g}},\,
\clip\Big({w_{t,g,s}(\theta)},1-{\varepsilon},1+{\varepsilon}\Big){\tilA_{t,g}}
\Big\}.
\end{equation}
\label{algline:update}
\STATE \textbf{return} $\theta_{t+1}$
\end{algorithmic}
\end{algorithm}

\begin{algorithm}[t]
\caption{\ouralg{} \textsc{Subroutine} (\ouralgac{}-\textsc{Sub})}
\label{alg:RepbetaPO_sub}
\begin{algorithmic}[1]
\REQUIRE Group size $G$, $\beta\in\bbR$,
${\lambda}>0$, rewards $\{r_{g}\}_{g=1}^G$ and representations
$\{h_{g}\}_{g=1}^G$.
\STATE \blue{\textbackslash\textbackslash Normalized leverage score computation.}
\STATE Set design matrix
$\Sigma=\lambda I_d+\sum_{{n}=1}^G {h_{n}}{h_{n}^\top}$ and leverage score
${\ell_{g}}={h_{g}^\top}{\Sigma^{-1}}{h_{g}}$.
\label{algline:leverage}
\STATE Set 
${\zeta_{g}}=G{\ell_{g}}$ and
${\bar\zeta_{g}}=\frac{{\zeta_{g}}}{(G^{-1}\sum_{{n}}{\zeta_{n}})}$.
\label{algline:leverage_normalize}
\STATE \blue{\textbackslash\textbackslash Advantage adjustment informed by information projection.}
\STATE Compute
${\widehat b_{\beta}}=\frac{\sum_g\bar\zeta_{{g}}^{\beta-1}r_{g}}
{\sum_g\bar\zeta_{g}^{\beta-1}}$
and ${A^\beta_{g}}={r_{g}}-{\widehat b_{\beta}}$.
\label{algline:adv}
\STATE Compute
${\widehat\mu_{\beta}}=\stopgrad\Big(
\frac{\sum_{{n}}{\bar\zeta_{n}^\beta}{A^\beta_{n}}}{\sum_{{n}}{\bar\zeta_{n}}}\Big)$ and
${\tilA_{g}}=\stopgrad\Big(\bar\zeta_{g}\big({\bar\zeta_{g}^{\beta-1}}{A^\beta_{g}}-{\widehat\mu_{\beta}}\big)\Big)$.
\label{algline:adv_normalize}
\STATE \textbf{return} $\{\tilA_{g}\}_{g=1}^G$.
\end{algorithmic}
\end{algorithm}

We present our algorithm, \ouralg{} (\ouralgac{}), in Algorithm~\ref{alg:RepbetaPO} and \ref{alg:RepbetaPO_sub}.
The algorithm first samples $G$ i.i.d.\ responses from the current policy ${P_{\theta_t}}(\cdot \mid x)$ for a given query $x$ (Line~\ref{algline:iidsample}).
The verifier then assigns each response a verified reward ${r_{t,g}}$ and extracts its representation ${h_{t,g}}\in\bbR^d$, and the operator $\stopgrad(\cdot)$ is the identity function in the forward pass and has zero derivative during optimization. (Line~\ref{algline:hiddenstate}).
Next, the advantage computation subroutine Algorithm~\ref{alg:RepbetaPO_sub} is invoked. In this subroutine, the design matrix ${\Sigma}$ and leverage scores ${\ell_{g}}$ are computed (Line~\ref{algline:leverage}),
which quantify the level of uncertainty and are widely adopted in the RL literature~\citep{soare2014best,tuyls2026representationbasedexplorationlanguagemodels}.
For stability, leverage scores are then normalized (Line~\ref{algline:leverage_normalize}).
The weighted baseline ${\widehat b_{\beta}}$ is then calculated, where the rare responses have larger weights in the baseline when $\beta\ge 1$ (Line~\ref{algline:adv}). 
The trajectory coefficients are adjusted so that the under-represented responses obtain larger advantages through $\bar\zeta_{g}^{\beta-1}$ in $\tilA_{g}$ and the outer $\bar\zeta_{g}$ compensates for the sampling frequency of these rare responses (Line~\ref{algline:adv_normalize}).
This yields more balanced updates across actions or responses, thus mitigating the over-sharpening effect of GRPO as in Lemma~\ref{lem:grpo_fails}.
Finally, with \ouralgac{} advantage $\{\tilA_{t,g}\}_{g=1}^G$, the algorithm optimizes the GRPO-style objective using the carefully constructed advantage ${\tilA_{t,g}}$ (Line~\ref{algline:update}).
During implementation, the only modification to the GRPO-style objective is the replacement of its original advantage with ${\tilA_{t,g}}$. 

For the simplicity of the analysis, we consider the single-context tabular model.
We present the simplified version of Algorithm~\ref{alg:RepbetaPO} in Algorithm~\ref{alg:betaBPO} in Appendix~\ref{app:simplification_bBPO}.
In the following, we show that the update follows the empirical projection flow induced by the $\beta$-Bregman divergence in Definition~\ref{def:betaBreg}.

\noindent
\textbf{Regularized Projection Path}
To characterize the policy under the training dynamics induced by Algorithm~\ref{alg:betaBPO}, we introduce the regularized projection path~\citep{csiszar1975idivergence,beck2003mirror,zhan2023policy}.
Given a pretrained policy $\pi^0$, a $\beta$-Bregman divergence $\rmD_\beta(\cdot\|\cdot)$ and ${\tau}\geq 0$, we define the \emph{Regularized Projection Path} as
\begin{equation}\label{eq:beta-projection-path}
  \pibpath(\tau)
  =\argmax_{\pi\in\DeltaK}\;
   {\tau}{\Jtab}(\pi)-\rmD_\beta(\pi\|\pi^0),
\end{equation}
where the parameter ${\tau}$ is a reward-constraint Lagrange multiplier for the information projection problem.
When $\tau=0$, the solution $\pibpath(0)=\pi^0$;
as $\tau$ increases, $\pibpath(\tau)$ tends to maintain a high expected reward.
We denote ${\Sbeta(\tau)}=\{i:{\pi_{\beta,i}(\tau)}>0\}$ as the set of active coordinates.

While the closed-form projection path can be obtained (see Lemma~\ref{lem:beta-closed-form}), the policy ${\pibpath(\tau)}$ is usually a parameterized neural network in modern generative models. Therefore, a gradient-based update that leads to ${\pibpath(\tau)}$ is required. We present the following \emph{projection flow} of the policy, which characterizes the gradient.
We suppress the notation ${\tau}$ when there is no risk of confusion.

\begin{theorem}[Projection flow]\label{thm:projection-flow}
Fix $\beta\in\bbR$, on every interval on which the active support ${\Sbeta}$ is fixed, the path $\pibpath(\tau)$~\eqref{eq:beta-projection-path} and the logit of the softmax policy $z_\beta$ satisfy
\begin{align}\label{eq:beta-policy-flow}
  {\dot{\pi}_{\beta,i}} = {\pi_{\beta,i}^{2-\beta}}(r_i-{b_{\beta}({\pibpath})}),
  \;
  \forall i\in {\Sbeta}
  \quad\mbox{and}\quad
  {\dot{z}_{\beta,i}} =
    \pi_{\beta,i}^{1-\beta}
    \bigl(r_i-b_{\beta}(\pibpath)\bigr)\cdot\mathbbm{1}\{ i\in{\Sbeta}\}
\end{align}
where ${b_{\beta}({\pibpath})} = \sum_{i\in {\Sbeta}}{\pi_{\beta,i}^{2-\beta}}r_i/\sum_{i\in {\Sbeta}}{\pi_{\beta,i}^{2-\beta}}.$
Equivalently, the policy velocity is the natural gradient induced by the $\beta$-Bregman divergence on the active coordinates
\begin{equation}  \label{eq:beta-steepest-flow}
  {\dot{\pibpath}} =\argmax_{{v\in\{\oneK^\top v=0,v_i=0,i\notin \Sbeta\}}}
   \bigg\{r^\top v -{\frac{1}{2}v^\top H_\beta(\pibpath)v}\bigg\}
   \quad
   \mbox{where} \;H_\beta(\pi)=\nabla^2\Phi_{\beta}(\pi) .
\end{equation}
\end{theorem}
Given $\beta\geq 1$, Theorem~\ref{thm:projection-flow} indicates that the rare and correct actions get more logit increments.
In particular, 
for two actions $i,j$ with $r_i=r_j$ and $\pi_i>\pi_j$, both actions get positive update as $\pi_{\beta,k}>0$ for $k=i,j$, but action $j$ get \textit{more} logit updates as $\pi_{\beta,j}^{1-\beta}>\pi_{\beta,i}^{1-\beta}$.
This mitigates the over-sharpening effect of GRPO in Lemma~\ref{lem:grpo_fails}.
We further show that the projection flow in Theorem~\ref{thm:projection-flow} leads to the policy with minimum divergence at matched expected reward.
Figure~\ref{fig:diagram} illustrates the difference in gradient dynamics between \ouralgac{} and \ac{grpo}.
\begin{proposition}[Minimum divergence at matched expected reward]\label{prop:matched-reward}
Fix $\beta\in\bbR$ and let $q(\tau)=\Jtab({\pibpath(\tau)})$.  For every ${\tau}\ge0$,
  ${\pibpath(\tau)}
  =\argmin_{{\pi\in\calM_{q(\tau)}}}\rmD_\beta(\pi\|\pi^0).$
More strongly,
  ${\pibpath(\tau)}
  =\argmin_{{\pi\in\calM_{\ge q(\tau)}}}\rmD_\beta(\pi\|\pi^0),$
and the minimizer is unique. 
\end{proposition}
This proposition suggests that the projection path defined in \eqref{eq:beta-projection-path} is an information projection at an expected reward level. By following the projection flow~\eqref{eq:beta-policy-flow}, we can arrive at this desired policy. 
We show that the updates given by Algorithm~\ref{alg:betaBPO} satisfy an empirical projection flow, given by the empirical observations.
Denote {$N_{t,i}=\sum_{g=1}^G\indic\{a_{t,g}=i\}$, $\widehat\pi_{t,i}=N_{t,i}/G$}, and ${\widehat{\mathcal S}_t}=\{i:{\widehat\pi_{t,i}}>0\}$.
\begin{proposition}[Empirical Projection Flow]\label{prop:empirical-beta-flow}
For deterministic action rewards, Algorithm~\ref{alg:betaBPO}
can be written as
$
  {z_{t+1}}={z_t}+{\eta}{\widehat g_{\beta,t}},
  \text{ and }
  {\widehat g_{\beta,t,i}}
  =
    \widehat\pi_{t,i}^{\,1-\beta}(r_i-{\widehat b_{\beta,t}})
    \cdot\mathbbm{1}\{i\in{\widehat{\mathcal S}_t}\},
$
where $\widehat b_{\beta,t}=\sum_{i\in{\widehat{\mathcal S}_t}}
                 {\widehat\pi_{t,i}^{\,2-\beta}}r_i/\sum_{i\in{\widehat{\mathcal S}_t}}
                 {\widehat\pi_{t,i}^{\,2-\beta}}$
Thus ${\widehat g_{\beta,t}}$ is exactly the $\beta$-projection logit flow for the
empirical policy on its active coordinates.
\end{proposition}

Proposition~\ref{prop:empirical-beta-flow} is a pathwise statement about the
empirical active simplex, where the update shares the same form as~\eqref{eq:beta-policy-flow} with $\pi_\beta$ replaced by the empirical $\hat{\pi}$.
In Theorem~\ref{thm:sampled-expected-beta-flow}, 
we show that the expected update direction converges to the exact projection flow of ${\pi}$.
In conclusion, Algorithm~\ref{alg:betaBPO} serves as an empirical flow of the exact projection flow in \eqref{eq:beta-policy-flow}.
We further compare \ouralgac{} with the existing methods in Appendix~\ref{app:discussions}.

\section{Experiments}\label{sec:exp}
In this section, we conduct extensive experiments to evaluate the design of \ouralgac{} in terms of accuracy and maintenance of diversity. We also compare \ouralgac{} with the other baselines.
Specifically, we consider two sets of experiments. First, to enable clear interpretation and exact characterization of the response distribution, we conduct experiments on the Hyper-grid task, a controlled discrete grid-based environment adopted in prior work~\citep{sinha2026expected}. 
We then extend our method to the post-training of \acp{llm} on popular mathematical tasks to showcase its empirical gains.
Lastly, an experiment on the HypoSpace~\citep{chen2026hypospace} benchmark, which covers causal inference, 3D reconstruction and boolean interaction, is presented in Appendix~\ref{app:hypospace}, which also demonstrates diversity-preserving property of \ouralgac{}. The code can be accessed via \url{https://github.com/Y-Hou/BetaBPO.git}.

\subsection{Experiment 1: Hyper-grid}
\begin{figure}[t]
      \centering
      \captionsetup[subfigure]{skip=2pt}

      \begin{subfigure}[t]{0.24\linewidth}
          \vspace{0pt}
          \centering
          \includegraphics[width=\linewidth]{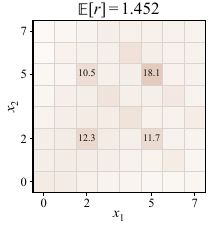}
          \caption{Base}
          \label{fig:hyper_heat_sft}
      \end{subfigure}%
      \makebox[0pt][l]{%
          \hspace*{-0.0002\linewidth}%
          \raisebox{-0.31\linewidth}[5pt][10pt]{%
              \includegraphics[
                  width=0.005050505\linewidth,
                  % height=0.312727273\linewidth
                  height=0.31\linewidth
              ]{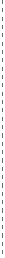}}%
      }
      \begin{subfigure}[t]{0.205\linewidth}
          \vspace{0pt}
          \centering
          \includegraphics[width=\linewidth]{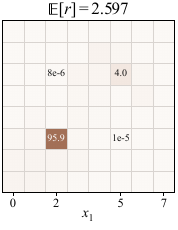}
          \caption{GRPO}
          \label{fig:hyper_heat_grpo}
      \end{subfigure}\hfill%
      \begin{subfigure}[t]{0.205\linewidth}
          \vspace{0pt}
          \centering
          \includegraphics[width=\linewidth]{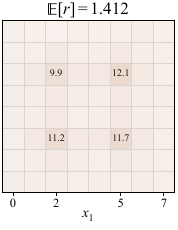}
          \caption{IPS-GRPO}
          \label{fig:hyper_heat_ips}
      \end{subfigure}\hfill%
      \begin{subfigure}[t]{0.205\linewidth}
          \vspace{0pt}
          \centering
          \includegraphics[width=\linewidth]{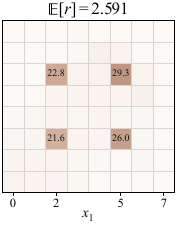}
          \caption{\ouralgac{}}
          \label{fig:hyper_heat_beta}
      \end{subfigure}\hfill%
      \begin{minipage}[t]{0.075\linewidth}
          \vspace{0pt}
          \centering
          \includegraphics[width=\linewidth]{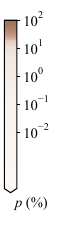}
      \end{minipage}

      \caption{Terminal probability distributions of the states on the Hyper-grid task ($n=2$, $H=8$) with cell annotations indicating peak probabilities.
      \ouralgac{} achieves near-optimal expected reward while preserving all four peak probabilities that existed in the base distribution.}
      \vspace{-1.5em}
      \label{fig:hyper_heat}
  \end{figure}

\textbf{Setup}
For the Hyper-grid task, we consider an $n$-dim discrete space $\calG = \{0,1,\dots,H-1\}^n$ where $n$ is the dimensionality of the hyper-grid and $H$ denotes the horizon along each coordinate. The model will always start at $\mathbf 0 = (0,\ldots,0)$ and at each step it can either choose and increase one coordinate by $1$ without exceeding $H-1$ or terminate the rollout to receive the terminal reward associated with the grid. 
The reward landscape is inspired by IPS-GRPO, with explicitly defined peak and adjacent regions. Let $\calP_{\mathtt{peak}}\subset\calG$ denote a set of $P$ peak states, and define their adjacent states as $\calP_{\mathtt{adj}}
=
\left\{
    \mathbf{x}\in\calG\setminus\calP_{\mathtt{peak}}:
    \exists\,\mathbf{p}\in\calP_{\mathtt{peak}},
    \ \|\mathbf{x}-\mathbf{p}\|_1=1
\right\}$. 
% For a terminating state at $\mathbf{x}_{\mathtt{ter}}\in\calG$, t
The terminal reward associated with $\mathbf{x}_{\mathtt{ter}}$ is $R = R_0+R_1 \mathbf{1}\{\mathbf{x}_{\mathtt{ter}} \in \calP_{\mathtt{peak}}\cup\calP_{\mathtt{adj}}\}+R_2\mathbf{1}\{\mathbf{x}_{\mathtt{ter}}\in\calP_{\mathtt{peak}}\}$ with $0<R_0<R_1<R_2$. 
In our experiments, we set $n=2$, $H=8$ and $P=4$, with $\calP_{\mathtt{peak}}=\{(2,2),(2,5),(5,2),(5,5)\}$. We also set $R_0 = 0.1, R_1 = 0.5, R_2 = 2$ as IPS-GRPO~\citep{sinha2026expected}. 
Therefore, the reward landscape has four global optima. We use a two-layer decoder-only Transformer as the policy model. 
Similar to the standard generative model training pipeline, we first perform \ac{sft} to obtain a base policy $\pi_{\theta_0}$ that induces a terminal distribution $P_{\mathrm{base}}$ with good coverage over the high-reward regions (Figure~\ref{fig:hyper_heat_sft}).
We then conduct training from this shared base using \ouralgac{}, IPS-GRPO, and GRPO. Further model and training details are provided in Appendix~\ref{app:exp-hypergrid}.

\noindent
\textbf{Experimental Results}
At each training step $t$, we compute the exact terminal distribution $P_t$ by enumerating action sequences and multiplying the conditional probabilities assigned to the actions: $P_t(\mathbf{x})=\sum_{a\in\mathcal{T}(\mathbf{x})}\prod_{s=1}^{|a|}\pi_{\theta_t}\big(a_s\mid a_{<s}\big),$
where $\theta_t$ denotes the policy parameters and $\mathcal{T}(a)$ contains all sequences starting at $\mathbf{0}$ and terminating at $\mathbf{x}$, including the final termination action. We evaluate $\KL(P_t\|P_{\mathrm{base}})$ with these exact terminal distributions $P_t$.

\begin{figure}[t]
    \centering
    \includegraphics[width=0.9\linewidth]{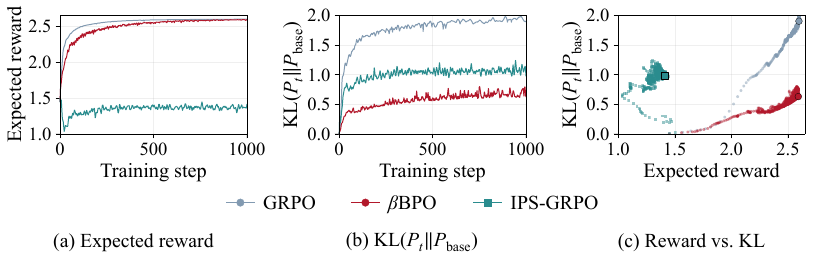}
    \caption{Training dynamics of the reward and $\KL$-divergence on the Hyper-grid
    task. 
    \ouralgac{} achieves near-optimal expected reward, and maintains the lowest $\KL$-divergence during training and at matched expected reward level.
    }
    \label{fig:hyper_dynamics}
    \vspace{-1.5em}
\end{figure}

Figure~\ref{fig:hyper_dynamics} presents the training dynamics of the expected reward and $\KL$-divergence. From Figure~\ref{fig:hyper_dynamics}(a) and (b), GRPO exhibits a sharp increase in both expected reward and divergence, indicating rapid concentration of probability mass on a subset of high-reward states, while IPS-GRPO maintains a good divergence but has degraded expected reward.
In comparison, \ouralgac{} steadily improves the expected reward with a more controlled growth in divergence, indicating better coverage of high-reward states. Moreover, in Figure~\ref{fig:hyper_dynamics}(c), by comparing checkpoints at matched expected reward, \ouralgac{} shows substantially lower divergence than GRPO.
These results suggest \ouralgac{} can attain the target reward while remaining closer to the base distribution, consistent with Proposition~\ref{prop:matched-reward}.

Figure~\ref{fig:hyper_heat} presents the final distribution over the states. It shows that \ouralgac{} achieves near-optimal reward comparable to GRPO while preserving all four peak probabilities, as the training dynamics suggest. In comparison, GRPO greatly concentrates mass on a \textbf{single} terminal state, supporting our theoretical findings in Lemma~\ref{lem:grpo_fails}.
IPS-GRPO instead approaches the reward-proportional target $P_t(\mathbf{x})\propto R(\mathbf{x})$~\citep{fan2026sharpening}, yielding a diverse but \textbf{suboptimal} policy.
These results strongly support our information projection approach, which can preserve the diversity in the correct actions while maximizing the expected reward. More comparisons with other methods are presented in Appendix~\ref{app:exp-hypergrid}.

\subsection{Experiment 2: \ac{llm} Post-training}
\textbf{Setup} 
For \ac{llm} post-training, we consider the \ac{rlvr} setup on mathematics tasks. Specifically,
we adopt Qwen2.5-Math-1.5B~\citep{yang2024qwen25mathtechnicalreportmathematical}, Qwen3-4B and Qwen3-8B models~\citep{yang2025qwen3technicalreport} as the base models and they are trained on the MATH~\citep{hendrycks2021measuring} and DAPO~\citep{yu2025dapo} datasets.
Our algorithm and the baselines are implemented via slime~\citep{zhu2025slime} framework with the standard parameter setup: during training,
$8$ rollouts will be generated for each query, 
the generation length is $3072$ for Qwen2.5-Math-1.5B and Qwen3-4B, and $8192$ for Qwen3-8B,
the learning rate is $10^{-6}$,
the KL and entropy coefficients are $0$ by default
and the rollout temperature is $1.0$. 
For the construction of the hidden states, \ouralgac{} adopts the same approach as RepExp~\citep{tuyls2026representationbasedexplorationlanguagemodels}, which has been proved to be effective under their setup.
We consider the baseline methods, including GRPO~\citep{Guo_2025}, MaxRL~\citep{tajwar2026maximum}, RexExp~\citep{tuyls2026representationbasedexplorationlanguagemodels} and IAC-GRPO~\citep{fan2026sharpening}.
The trained models are evaluated by the $\pass@k$ metric on 
AIME 2025~\citep{aime25}, AIME 2026~\citep{aime26} and BeyondAIME~\citep{bytedance_seed_2025_beyondaime}.

Furthermore, as Proposition~\ref{prop:matched-reward} indicates, the $\beta$-Bregman projection flow can lead to the minimum divergence at the matched expected reward level,
we evaluate the token-level $\KL$-divergences\footnote{Although the token-level $\KL$-divergence differs from the trajectory-level $\KL$-divergence, it is widely used in the literature as a tractable proxy, since direct computation over the full trajectory space $\calX^*$ is impractical.}, 
\begin{align}\label{eq:test-kl}
\vspace{-0.7em}
\widehat{D}_{\KL}(P_\theta\|P_0)
=
\frac{1}{|\mathcal{D}_{\mathrm{test}}|}
\sum_{(x,y)\in\mathcal{D}_{\mathrm{test}}}
\frac{1}{|y|}
\sum_{t=1}^{|y|}
\KL\Big(\pi_{\theta}(v \mid x,y_{<t})\big\|\pi_0(v \mid x,y_{<t})\Big).
% \vspace{-0.5em}
\end{align}
which is computed by randomly choosing $5$ responses for each query in the test set.

Lastly, \ouralgac{} involves weighting the responses \textbf{within each group}, and there are \textbf{cross-query} weighting methods, where all responses of a query share the same weight in the objective function and different query groups carry different weights~\citep{tajwar2026maximum}.
We conduct \ouralgac{} with MaxRL~\citep{tajwar2026maximum}, where each group is weighted by the reciprocal of the number of correct responses, to demonstrate that \ouralgac{} is readily integrated with these methods.

\begin{figure}[t]
        \centering
        \includegraphics[width=\linewidth]{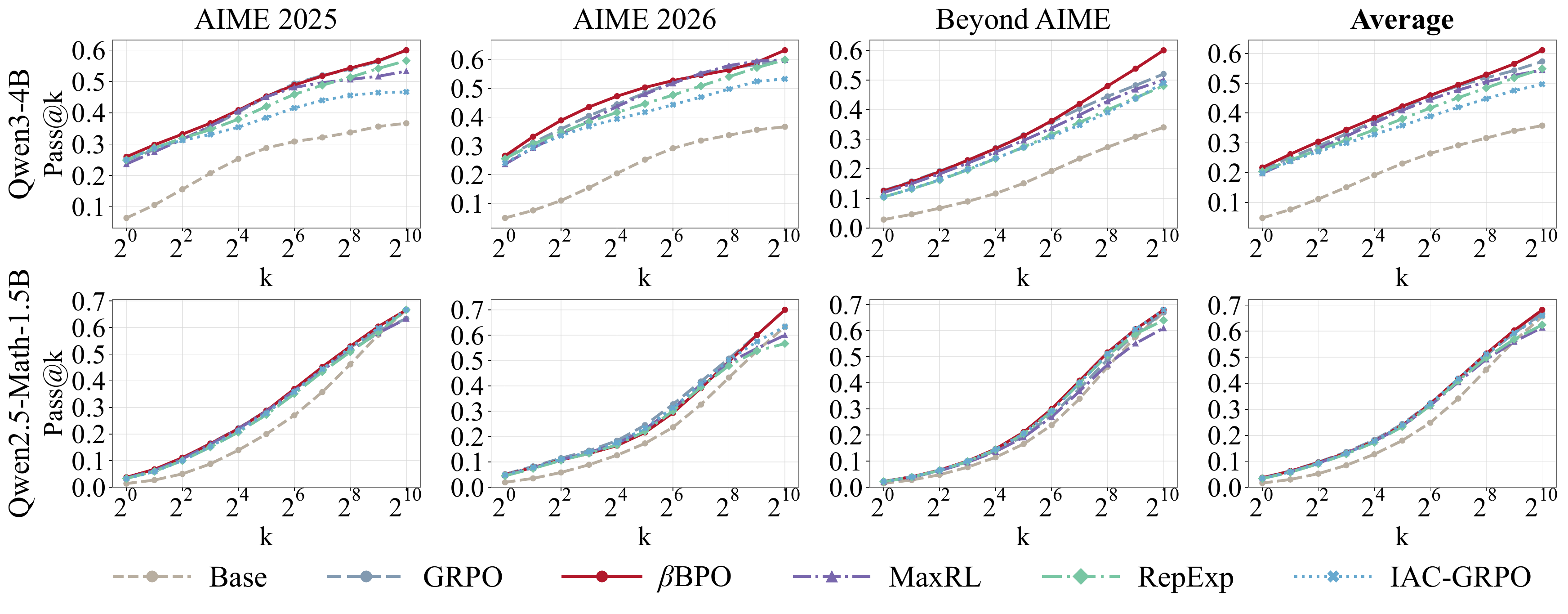}
        \vspace{-2em}
    \caption{$\pass@k$ performance on the test benchmarks. \ouralgac{} demonstrates better performance, especially when $k$ is large. This indicates better diversity thanks to the principled algorithmic design, inspired by information projection.}
    \label{fig:avg_aime}
\end{figure}

\noindent
\textbf{Experimental Results}
Figure~\ref{fig:avg_aime} showcases the $\pass@k$ performance of our method \ouralgac{} and the baseline methods over the test benchmarks. Following previous works, the $\pass@k$ metrics usually do not require an error bar, as each data point is already averaged over large samples~\citep{tajwar2026maximum,tuyls2026representationbasedexplorationlanguagemodels}.
Across the models, \ouralgac{} and the baselines consistently improve mean accuracy ($\pass@1$) compared to the base model, indicating better inference efficiency yield by the \ac{rl} post-training stage. 
As $k$ increases, the performance of models diverges: the standard GRPO algorithm shows diminishing gains with more responses, whereas \ouralgac{} keeps the upward trend up to $k=1024$.
Specifically, on Qwen3-4B, \ouralgac{} achieves a $\pass@1024$ of $61.1\%$, surpassing $57.3\%$ of the runner-up model by $3.8$ percentage points. Results for Qwen3-8B, reported in Appendix~\ref{app:exp}, show a gain of $6.5$ percentage points in $\pass@512$.

\begin{figure*}[t]
    \centering

    % Shared figure block
    \begin{minipage}[t]{0.5\textwidth}
    \vspace{0pt}
        \centering

        \begin{subfigure}[t]{0.49\linewidth}
            \centering
            \includegraphics[width=\linewidth]{
                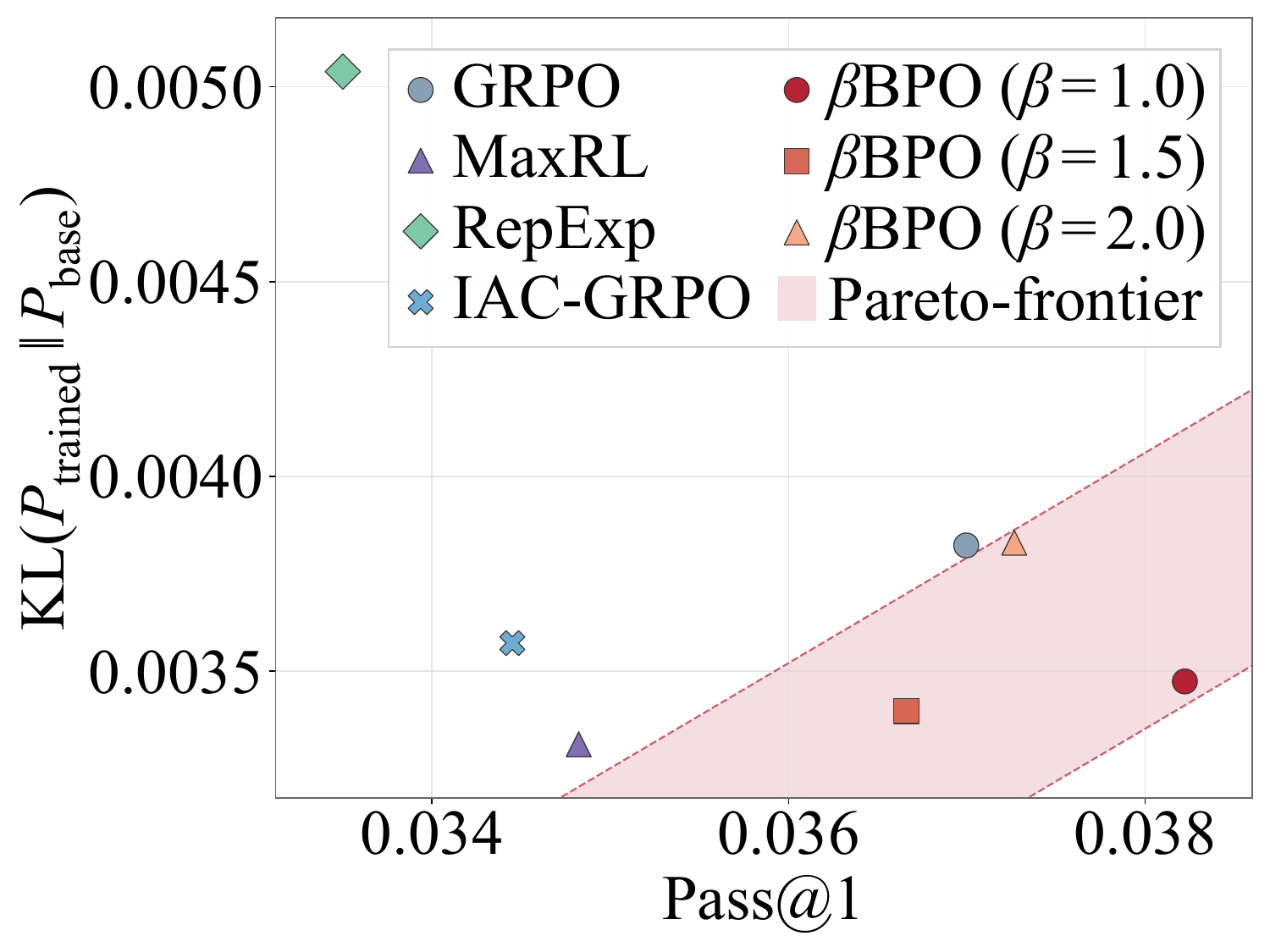
            }
            \caption{Qwen2.5-Math-1.5B}
            \label{fig:qwen2.5_kl_vs_pass1}
        \end{subfigure}
        \hfill
        \begin{subfigure}[t]{0.49\linewidth}
            \centering
            \includegraphics[width=\linewidth]{
                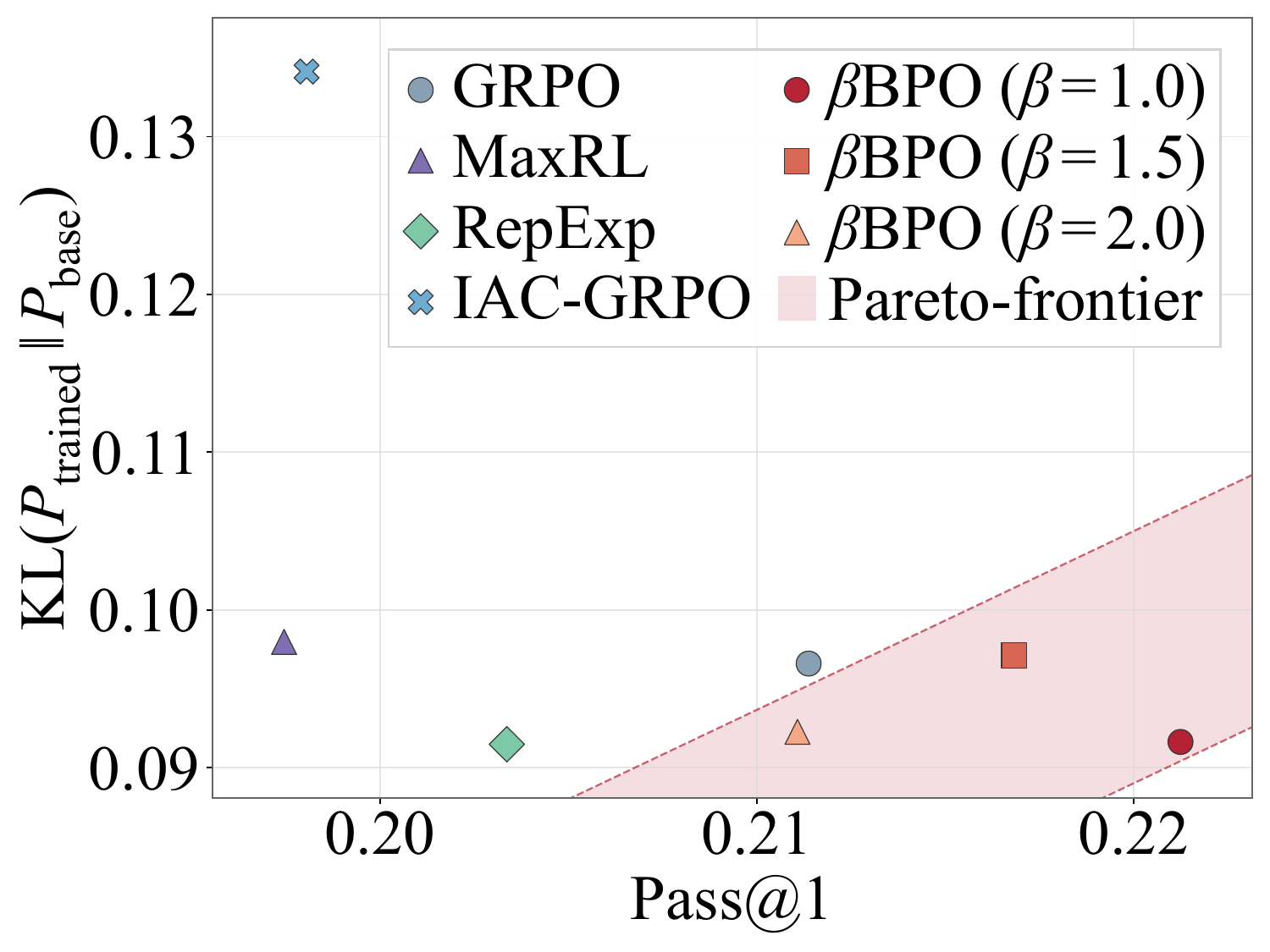
            }
            \caption{Qwen3-4B}
            \label{fig:qwen3_4b_kl_vs_pass1}
        \end{subfigure}

        \caption{Average token-level $\KL$-divergence versus average accuracy.
        \ouralgac{} achieves the Pareto frontier of these two objectives.}
        \label{fig:div_vs_pass1}
    \end{minipage}
    \hfill
    % Table block
    \begin{minipage}[t]{0.45\textwidth}
    \vspace{1pt}
        \centering
        % \scriptsize
        \footnotesize
        \setlength{\tabcolsep}{2.5pt}
        \begin{tabular}{@{}lccc@{}}
            \toprule
            $\pass@k$
            & MaxRL
            & $\beta$BPO
            & \cellcolor{highlightcol}$\beta$BPO + MaxRL \\
            \midrule

            \multicolumn{4}{@{}l}{\textit{Qwen2.5-Math-1.5B}} \\
            \quad $k=1$
            & 0.035
            & 0.038
            & \cellcolor{highlightcol}0.037 \\
            \quad $k=1024$
            & 0.633
            & 0.667
            & \cellcolor{highlightcol}\textbf{0.733} \\
            \midrule

            \multicolumn{4}{@{}l}{\textit{Qwen3-4B}} \\
            \quad $k=1$
            & 0.236
            & 0.260
            & \cellcolor{highlightcol}0.260 \\
            \quad $k=1024$
            & 0.533
            & \textbf{0.600}
            & \cellcolor{highlightcol}\textbf{0.600} \\
            \bottomrule
        \end{tabular}
        \vspace{0.2em}
        \captionof{table}{Integration of \ouralgac{} with MaxRL. Both methods benefit from the integration.}
        \label{tab:integration}
    \end{minipage}
    \vspace{-1em}
\end{figure*}

Figure~\ref{fig:div_vs_pass1} reports the average divergence with respect to accuracy, and the result for $\beta$-Bregman divergence with $\beta=1.5$ and $2.0$ in Appendix~\ref{app:ablation_beta}.
It shows that \ouralgac{} has managed to achieve the Pareto frontier of $\KL$-divergence and accuracy, i.e., with matched accuracy, \ouralgac{} achieves smaller divergence compared to other baselines. 
This corroborates the intuition given by our theoretical derivation in Proposition~\ref{prop:matched-reward}.

Finally, Table~\ref{tab:integration} presents the evaluation results of the integrated methods on AIME 2025.
The results show that both MaxRL and \ouralgac{} benefit from the integration, suggesting that both within-group diversity, which is the focus of \ouralgac{}, and cross-query weighting, which is targeted by MaxRL, are both important in preserving the diversity of the responses of the base model. This supports that \ouralgac{} is \textbf{orthogonal} and can also be integrated with the existing cross-query methods.

We present more discussion regarding the choice of $\beta$, the use of entropy regularization, and the construction of the representation in Appendix~\ref{app:exp_math}.

An additional experiment on another benchmark HypoSpace~\citep{chen2026hypospace} is postponed to Appendix~\ref{app:hypospace}, which also demonstrates diversity-preserving property of \ouralgac{}.

\section{Conclusions}\label{sec:conclusion}
We introduced \ouralgac{} to mitigate the over-sharpening effect in \ac{rlvr} through information projection. 
In a single-context tabular model, we showed that GRPO amplifies probability differences among equally correct actions, whereas the $\beta$-Bregman projection flow minimizes divergence from the base policy at every attained reward level. 
These findings are corroborated by the empirical studies on Hyper-grid and mathematical reasoning, which demonstrate improved diversity and a better divergence–accuracy tradeoff, while maintaining competitive $\pass@1$ and improving $\pass@k$ at large sampling budgets. These findings support information projection as a principled framework for diversity-preserving \ac{rlvr}.
The limitation of our study is its focus on LLMs, and the applicability of our method to multi-modal models remains to be investigated.

\section*{Acknowledgement}
Dirk Bergemann gratefully acknowledges financial support from UK DSIT (AP-S2-100058), NSF (SES 2519400), and ONR MURI (N00014-24-1-2742). Zhuoran Yang gratefully acknowledges financial support from UK DSIT (AP-S2-100058) and NSF (DMS 2413243).

\newpage
\bibliographystyle{plainnat}
\bibliography{reference}

\newpage 

\appendix

\section{Discussion and Comparison with Existing Works}\label{app:discussions}

We compare our information-projection guided approach with the existing literature.

Firstly, our approach is related to $\KL$-regularized policy optimization, which typically maximizes ${\Jtab}(\pi)-{\lambdaKL} \KL(\pi\|\pi^0)$ for a fixed reference policy $\pi^0$~\citep{geist2019theory,ouyang2022training}. 
When this objective is optimized \emph{exactly} over the probability simplex, its solution coincides with the $\beta=1$ in our projection path, with projection time ${\tau}=\lambda_{\KL}^{-1}$. 
However, standard Euclidean-gradient PPO or GRPO updates \textbf{need not trace the corresponding minimum-KL path} at intermediate reward levels.
Our update is derived directly from the projection flow and extends it to the $\beta$-Bregman family. 
The parameter $\beta$ controls the geometry independently of the reward-regularization tradeoff: KL ($\beta=1$) preserves the reference ratios among equally rewarded actions, whereas $\beta>1$ can redistribute mass toward underrepresented rewarded actions.

Secondly, both \citet{tuyls2026representationbasedexplorationlanguagemodels} and \ouralgac{} adopt a representation-based approach. Specifically, the aggregated last-layer hidden states are used as the features of the generated responses.
However, they are used for \textbf{different purposes}. 
\citet{tuyls2026representationbasedexplorationlanguagemodels} makes use of the hidden states to get the \emph{exploration bonus}, which is \textbf{added} to the advantage in the standard GRPO pipeline and encourages exploration over the more uncertain directions. 
In contrast, \ouralgac{} uses these representations to construct a proxy for \emph{inverse effective sample counts} in feature space, which \textbf{multiplicatively} reweights the adjusted advantage (see Line~\ref{algline:adv_normalize}). In the single-context tabular setting, we show that this proxy is exactly proportional to the inverse empirical action probabilities (see Lemma~\ref{lem:tabular-reduction}).

Thirdly, \citet{shenfeld2026rls} shows that conditioning a policy on \textit{binary-reward} success is a KL I-projection and analyze an alternating procedure with exact or summably inexact M-projections that selects a $\KL$-minimal optimal policy. During experiment, they conduct GRPO for binary reward without explicit KL regularization.
The Euclidean parameter-gradient updates used by GRPO generally \textbf{do not realize this operator}: a gradient step toward an M-projection is not its minimizer, and ordinary logit-gradient dynamics amplify probability differences among responses with identical rewards.
We characterize this projection gap and \textbf{derive dynamics that achieve the  minimum-divergence} at \emph{every attained reward level} for general reward \textit{beyond the binary case}.
The construction is further extended to a $\beta$-Bregman family whose geometry controls whether reward-equivalent reasoning responses or actions are sharpened, preserved, or equalized.

Fourthly, a related line of work maintains policy diversity through \textbf{reweighting}. 
\citet{he2025rewarding} and \citet{hu-etal-2026-rewarding} down-weight the advantages of high-probability actions, scaling them by the rank of a response's unlikeliness and by an inverse power of its cluster size, respectively. \citet{sinha2026expected} instead rescales each reward by the inverse of its probability, which induces a stationary distribution proportional to the reward vector; the resulting policy is therefore optimal only for binary rewards.
\citet{fan2026sharpening} down-weights the advantages of positive samples alone.
% In all of these cases, the reweighting coefficients are chosen heuristically.
In comparison, our algorithm is derived from a \textbf{principled information-projection view}, in which the coefficients are determined by the requirement that the update follow the projection flow.

Lastly, a line of work investigates the properties of policy gradient algorithms in bandit settings. \citet{mei2020on} study the convergence properties of softmax policy gradient, while \citet{mei2020escaping} show that softmax policy gradient can be slow to escape the corners of the probability simplex. More recently, \citet{osband2026delightful} propose the delightful policy gradient, which deliberately introduces bias into the policy gradient and has subsequently been shown to mitigate the slow corner-escaping problem~\citep{mei2026delightful}. In a similar spirit, we study the properties of a simplified version of \ouralgac{} in a single-context tabular setting, analogous to the bandit setting, and identify an undesirable over-sharpening phenomenon in GRPO through gradient flow analysis. Rather than preserving the unbiasedness of the policy gradient, our proposed \ouralgac{} modifies the policy gradient to better preserve policy diversity while attaining a given reward threshold. We further corroborate our theoretical findings through extensive experiments.

\section{Simplification of \ouralgac{} on Single-Context Tabular Model}\label{app:simplification_bBPO}

In this appendix, we provide a simplification of Algorithm~\ref{alg:RepbetaPO} on the single-context tabular model, as presented Algorithm~\ref{alg:betaBPO}.
It firstly initialize the current policy $\pi_t$ by the logits $z_t$, and also samples a group of $G$ i.i.d. actions $\{{a_{t,g}}\}_{g=1}^G$ (Line~\ref{algline2:iidsample}). 
Then the rewards of the sampled actions $\{r_{{a_{t,g}}}\}_{g=1}^G$ are observed and the empirical distribution ${\widehat{\pi}_{t}}$ can be computed (Line~\ref{algline2:emp_distr}).
Afterwards, the baseline ${\widehat b_{\beta,t}}$ is computed (Line~\ref{algline2:baseline}).
Then, the coordinate increment for each sample is accumulated, where the power is $-\beta$ as the aggregation over the $G$ occurrences contributes one additional factor of ${\widehat{\pi}_{t,i}}$ (Line~\ref{algline2:update}).
Lastly, it returns the updated logits (Line~\ref{algline2:return}).

\begin{algorithm}[t]
\caption{\ouralg{} }
\label{alg:betaBPO}
\begin{algorithmic}[1]
\REQUIRE Logits $z_t\in\bbR^K$, rewards $\{r_i\}_{i=1}^K$,
$\beta\in\bbR$, group size $G\in\bbN$, learning rate ${\eta}>0$
\STATE Set $\pi_t=\softmax(z_t)$ and sample
${a_{t,1}},\ldots,{a_{t,G}}\overset{\mathrm{i.i.d.}}{\sim}\pi_t$.
\label{algline2:iidsample}
\STATE Observe $r_{t,g}=r_{{a_{t,g}}}$ and compute ${\widehat{\pi}_{t,i}}=G^{-1}\sum_{g=1}^G{\indic}\{{a_{t,g}}=i\}$.
\label{algline2:emp_distr}
\STATE Compute
    $
        {\widehat b_{\beta,t}}
        =\stopgrad\bigg(
        \frac{\sum_{g=1}^G{\widehat{\pi}_{t,a_{t,g}}}^{\,1-\beta}r_{t,g}}
        {\sum_{g=1}^G{\widehat{\pi}_{t,a_{t,g}}}^{\,1-\beta}}
        \bigg)$
    and $z_{t+1}\leftarrow z_t.
    $
    \label{algline2:baseline}
\FOR{$g=1,\ldots,G$}
\STATE
$
z_{t+1,{a_{t,g}}}
\leftarrow
z_{t+1,{a_{t,g}}}
+\frac{{\eta}}{G}
{\widehat{\pi}_{t,a_{t,g}}}^{-\beta}
\bigl(r_{t,g}-{\widehat b_{\beta,t}}\bigr).
$
\label{algline2:update}
\ENDFOR
\STATE \textbf{return} $z_{t+1}$ \label{algline2:return}
\end{algorithmic}
\end{algorithm}

To show that it is a simplification of Algorithm~\ref{alg:RepbetaPO}, we present the following lemma.

\begin{lemma}[Tabular Reduction of Algorithm~\ref{alg:RepbetaPO}]\label{lem:tabular-reduction}
Consider the single-context tabular model with $\theta_t=z_t$, ${T_{t,g}}=1$, ${h(i)=\mathbf e_i}$, and ${d=K}$.
Let $N_{t,i}=\sum_{g=1}^G{\indic}\{{a_{t,g}}=i\}, {\widehat{\pi}_{t,i}}=\frac{N_{t,i}}{G},$ and suppose $N_{t,i}>0$ for every $i\in[K]$. 
In the ridgeless limit ${\lambda}\downarrow0$, Algorithm~\ref{alg:RepbetaPO} has
$$
{\bar\zeta_{t,g}} = \frac{1}{K}{\widehat{\pi}_{t,a_{t,g}}}^{-1}
\quad\mbox{and}\quad
{\widehat b_{\beta,t}} = \frac{\sum_{g=1}^G {\widehat{\pi}_{t,a_{t,g}}}^{\,1-\beta}r_{t,g}}
{\sum_{g=1}^G {\widehat{\pi}_{t,a_{t,g}}}^{\,1-\beta}}.
$$
Define the empirical logit direction generated by Algorithm~\ref{alg:betaBPO} as
\begin{align}
    {\widehat g_{\beta,t,i}}
    =
    \begin{cases}
    {\widehat{\pi}_{t,i}}^{\,1-\beta}(r_i-{\widehat b_{\beta,t}}),
    & {\widehat{\pi}_{t,i}}>0,\\
    0,
    & {\widehat{\pi}_{t,i}}=0.
    \end{cases}
\end{align}
The gradient of Algorithm~\ref{alg:RepbetaPO} then satisfies
$
\nabla_z\hatJ_{\beta,t}(z)\Big|_{z=z_t}
=K^{-\beta}{\widehat g_{\beta,t}}
-K^{-1}{\widehat\mu_{\beta,t}}{\oneK}
$
on the event that every action is observed. Consequently, Algorithm~\ref{alg:RepbetaPO} and Algorithm~\ref{alg:betaBPO} produce the same updated softmax policy after the learning-rate identification ${\eta}=K^{-\beta}{\eta}.$
\end{lemma}

\begin{proof}
Since ${h(i)=\mathbf e_i}$,
$
    {\Sigma_t}
    =
    \sum_{g=1}^G {\mathbf e_{a_{t,g}}\mathbf e_{a_{t,g}}^\top}
    =
    \diag(N_{t,1},\ldots,N_{t,K})
$
in the limit ${\lambda}\downarrow0$. Hence, whenever ${a_{t,g}}$ is action $i$, we have
\begin{align}
    {\ell_{t,g}}=N_{t,i}^{-1},
    \quad \mbox{and}\quad
    {\zeta_{t,g}}=G{\ell_{t,g}}={\widehat{\pi}_{t,i}}^{-1}.
\end{align}
Because every action is observed,
$$
\frac1G\sum_{g=1}^G{\zeta_{t,g}}
=
\frac1G\sum_{i=1}^KN_{t,i}\frac{G}{N_{t,i}}
=K,
$$
which proves
$$
{\bar\zeta_{t,g}}=K^{-1}{\widehat{\pi}_{t,a_{t,g}}}^{-1}.
$$
Substitution into the definition of ${\widehat b_{\beta,t}}$ cancels the common factor $K^{1-\beta}$ and gives the stated baseline.
Recall that
$$
{\widehat\mu_{\beta,t}}
    =
    \frac{\sum_{g=1}^G{\bar\zeta_{t,g}}^\beta {A^\beta_{t,g}}}
         {\sum_{g=1}^G{\bar\zeta_{t,g}}},
\qquad
{\tilA_{t,g}}
    =
    {\bar\zeta_{t,g}}^\beta {A^\beta_{t,g}}
    -{\widehat\mu_{\beta,t}}{\bar\zeta_{t,g}}.
$$
It follows that
$$
\sum_{g=1}^G{\tilA_{t,g}}
=
    \sum_{g=1}^G{\bar\zeta_{t,g}}^\beta {A^\beta_{t,g}}
    -{\widehat\mu_{\beta,t}}\sum_{g=1}^G{\bar\zeta_{t,g}}
=
    0.
$$

At $z=z_t$, every importance ratio equals one, so clipping is locally inactive and
$$
\nabla_z {w_{t,g,1}}(z_t)={\mathbf e_{a_{t,g}}}-\pi_t.
$$
Therefore,
\begin{align*}
\nabla_z\hatJ_{\beta,t}(z)\Big|_{z=z_t}
=
\frac1G\sum_{g=1}^G
{\tilA_{t,g}}({\mathbf e_{a_{t,g}}}-\pi_t)
=
\frac1G\sum_{g=1}^G{\tilA_{t,g}}{\mathbf e_{a_{t,g}}},
\end{align*}
where the last equality follows from
$\sum_{g=1}^G{\tilA_{t,g}}=0$.

Since ${A^\beta_{t,g}}=r_{t,g}-{\widehat b_{\beta,t}}$ and ${\bar\zeta_{t,g}}=K^{-1}{\widehat{\pi}_{t,a_{t,g}}}^{-1}$, we have
$$
{\tilA_{t,g}}
=
K^{-\beta}{\widehat{\pi}_{t,a_{t,g}}}^{-\beta}
(r_{t,g}-{\widehat b_{\beta,t}})
-
K^{-1}{\widehat\mu_{\beta,t}}
{\widehat{\pi}_{t,a_{t,g}}}^{-1}.
$$
Grouping the $N_{t,i}$ occurrences of action $i$ yields
\begin{align*}
\Big[
\nabla_z\hatJ_{\beta,t}(z)\Big|_{z=z_t}
\Big]_i
&=
\frac{N_{t,i}}{G}
\Big[
K^{-\beta}{\widehat{\pi}_{t,i}}^{-\beta}
(r_i-{\widehat b_{\beta,t}})
-
K^{-1}{\widehat\mu_{\beta,t}}{\widehat{\pi}_{t,i}}^{-1}
\Big]\\
&=
K^{-\beta}{\widehat{\pi}_{t,i}}^{\,1-\beta}
(r_i-{\widehat b_{\beta,t}})
-
K^{-1}{\widehat\mu_{\beta,t}}\\
&=
K^{-\beta}{\widehat g_{\beta,t,i}}
-
K^{-1}{\widehat\mu_{\beta,t}}.
\end{align*}
Thus,
$$
\nabla_z\hatJ_{\beta,t}(z)\Big|_{z=z_t}
=
K^{-\beta}{\widehat g_{\beta,t}}
-
K^{-1}{\widehat\mu_{\beta,t}}{\oneK}.
$$

Algorithm~\ref{alg:betaBPO} accumulates the direction ${\widehat g_{\beta,t}}$. The remaining term is common to every logit and therefore does not affect softmax:
$$
\softmax\left(
z_t+{\eta}K^{-\beta}{\widehat g_{\beta,t}}
-{\eta}K^{-1}{\widehat\mu_{\beta,t}}{\oneK}
\right)
=
\softmax\left(
z_t+{\eta}K^{-\beta}{\widehat g_{\beta,t}}
\right).
$$
Taking ${\eta}=K^{-\beta}{\eta}$ proves the result.
\end{proof}

\section{More Experimental Results}\label{app:exp}

\subsection{Further Details and Results on the Hyper-grid Experiment}
\label{app:exp-hypergrid}

\paragraph{Model architecture}
We use a two-layer decoder-only Transformer with hidden dimension $128$, four attention heads per layer, and feed-forward networks with intermediate dimension $256$ and GELU activations.

\paragraph{SFT initialization}
We construct a fixed demonstration dataset from valid trajectories starting at $\mathbf{0}$ and terminating at $\mathbf{x} \in \calP_{\mathtt{peak}}$. SFT minimizes next-action cross-entropy over these trajectories, including the final termination action. Each update samples $128$ trajectories with replacement from the fixed demonstration dataset and applies Adam with learning rate $10^{-4}$. The checkpoint after $75$ updates serves as the shared base for \ouralgac{}, IPS-GRPO, and GRPO.

\paragraph{RL training}
We train \ouralgac{}, IPS-GRPO, and GRPO for $1{,}000$ updates using Adam with learning rate $3\times10^{-5}$, sampling $1{,}024$ fresh on-policy trajectories per update.

\subsubsection{Results of other baselines}
As the Hyper-Grid task shows a clear characterization of each method, we further conduct the experiments on Hyper-Grid with other baseline methods with two experimental setups. The empirical results suggest \ouralgac{} achieves the minimum divergence at matched accuracy.

\begin{figure}[h]
    \centering
    \includegraphics[width=0.9\linewidth]{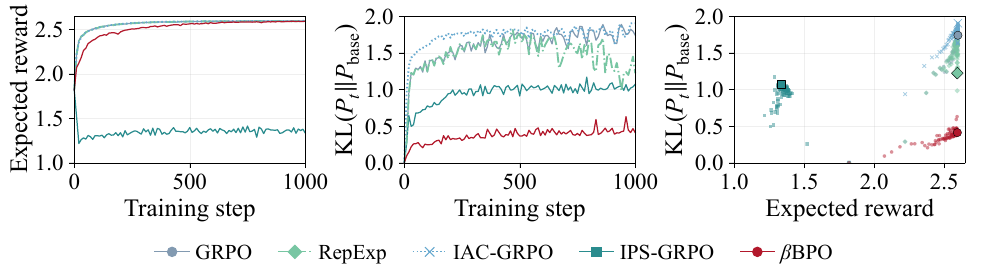}
    \caption{Training dynamics of the reward and $\KL$-divergence on the Hyper-grid task for different baselines.
    \ouralgac{} achieves near-optimal expected reward, and maintains the lowest $\KL$-divergence during training and at matched expected reward level.
    }
    \label{fig:hyper_dynamics_all_baselines}
    \vspace{-1.5em}
\end{figure}

\begin{figure}[h]
    \centering
    \includegraphics[width=1\linewidth]{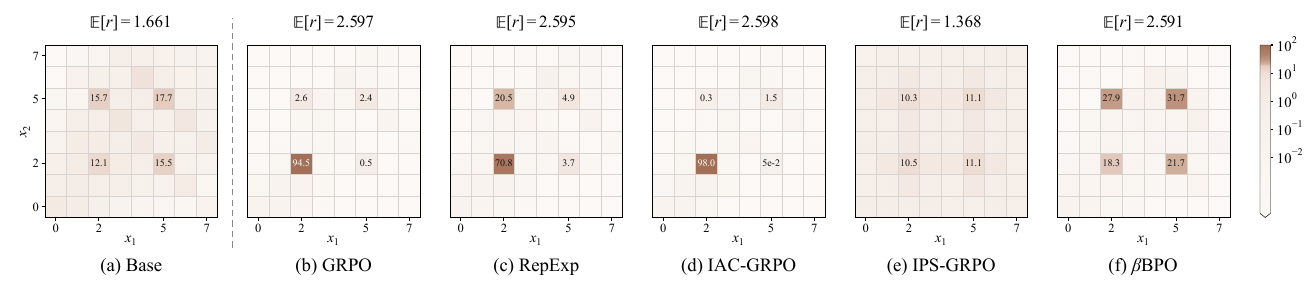}
    \caption{Terminal probability distributions of the states on the Hyper-grid task.
    \ouralgac{} achieves near-optimal expected reward, and preserves the peak probabilities in the base distribution.
    }
    \label{fig:hyper_dynamics_all_baselines_heat}
    \vspace{-1.5em}
\end{figure}

\textbf{In Experiment 1}, we conduct IAC-GRPO and RepExp which adopts a bonus parameter $b=0.01$ , while MaxRL is not applicable to this single task Hyper-Grid as it is a cross-prompt reweighting method. The models are trained and evaluated across 10 different seeds. The result is presented in Table~\ref{tab:hypergrid_comparison} and Figures~\ref{fig:hyper_dynamics_all_baselines} and~\ref{fig:hyper_dynamics_all_baselines_heat}, which show \ouralgac{} keeps $3.8$ out of $4$ peak modes, achieves the highest expected reward and achieves the lowest KL-divergence compared to the other methods.

%exp 1
\begin{table}[h]
    \centering
    \small
    \setlength{\tabcolsep}{4pt}
    \begin{tabular}{@{}lccc@{}}
        \toprule
        \textbf{Method} & \textbf{Reward} & \textbf{KL} & \textbf{Peaks (/4)} \\
        \midrule
        \textbf{\ouralgac{}} 
        & $2.591\pm0.003$ & $\mathbf{0.59\pm0.13}$ & $\mathbf{3.8\pm0.4}$ \\
        RepExp   
        & $2.595\pm0.001$ & $1.47\pm0.31$ & $2.3\pm0.7$ \\
        GRPO     
        & $2.597\pm0.000$ & $1.86\pm0.19$ & $1.1\pm0.3$ \\
        IAC-GRPO 
        & $2.598\pm0.000$ & $2.02\pm0.18$ & $1.0\pm0.0$ \\
        \bottomrule
    \end{tabular}
    \caption{Comparison on the single-task Hyper-Grid.
    A peak mode is maintained if its final probability is at least $0.05$.
    \ouralgac{} maintains the most peak modes and achieves the lowest KL divergence.}
    \label{tab:hypergrid_comparison}
\end{table}

\textbf{In Experiment 2}, in order to examine the performance of MaxRL, we designed a two-task Hyper-Grid problem by adding a new grid task. Specifically,
\begin{itemize}[leftmargin=*]
    \item \textbf{Task A:} The \textbf{original} task which uses $(2,2)$, $(2,5)$, $(5,2)$, $(5,5)$ as 4 peaks.
    \item \textbf{Task B:} A \textbf{new} task that uses 
    $(1,4)$, $(3,1)$, $(4,6)$, $(6,3)$ as 4 peaks.
    \item \textbf{Other setups:} The reward function on the grid is the same. The task index (A or B) is added to the prompt and these two tasks are mixed with ratio $1:1$ during training.
\end{itemize}
The results are shown in Table~\ref{tab:two_task_hypergrid}. We observe the same result: \ouralgac{} achieves the lowest KL-divergence and retains the most peaks.

\begin{table}[ht]
    \centering
    \small
    \setlength{\tabcolsep}{4pt}
    \begin{tabular}{@{}lccccc@{}}
        \toprule
        \textbf{Method} & \textbf{Reward}
        & \multicolumn{3}{c}{\textbf{KL}}
        & \textbf{Peaks (/8)} \\
        \cmidrule(lr){3-5}
        & & \textbf{Task A} & \textbf{Task B} & \textbf{Mean} & \\
        \midrule
        \textbf{\ouralgac{}}
        & $2.591\pm0.003$
        & $\mathbf{0.76\pm0.23}$ & $\mathbf{1.24\pm0.37}$
        & $\mathbf{1.00\pm0.21}$ & $\mathbf{6.2\pm1.4}$ \\
        RepExp
        & $2.595\pm0.001$
        & $1.43\pm0.44$ & $1.37\pm0.21$
        & $1.40\pm0.25$ & $4.6\pm0.5$ \\
        MaxRL
        & $2.592\pm0.001$
        & $1.99\pm0.23$ & $1.57\pm0.22$
        & $1.78\pm0.15$ & $2.3\pm0.5$ \\
        GRPO
        & $2.598\pm0.000$
        & $2.08\pm0.28$ & $1.63\pm0.23$
        & $1.86\pm0.20$ & $2.3\pm0.5$ \\
        IAC-GRPO
        & $2.598\pm0.000$
        & $2.20\pm0.26$ & $1.63\pm0.23$
        & $1.92\pm0.16$ & $2.0\pm0.0$ \\
        \bottomrule
    \end{tabular}
    \caption{Comparison on the two-task Hyper-Grid.
    Reward and mean KL divergence are averaged over the two tasks.
    \ouralgac{} maintains the most peak modes and achieves the lowest KL divergence.}\label{tab:two_task_hypergrid}
\end{table}

\begin{figure}[ht]
    \centering
    \includegraphics[width=0.9\linewidth]{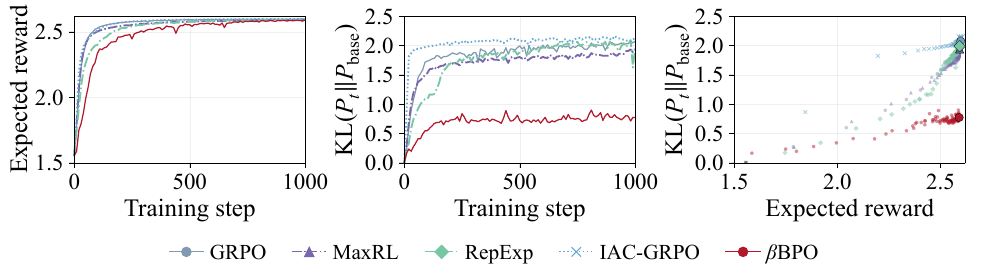}
    \caption{Training dynamics of the reward and $\KL$-divergence on the Hyper-grid experiment with $2$ tasks.
    \ouralgac{} achieves near-optimal expected reward in both Task A and B, and maintains the lowest $\KL$-divergence during training and at matched expected reward level.
    }
    \label{fig:hyper_dynamics_all_baselines_2tasks}
    \vspace{-1.5em}
\end{figure}

\begin{figure}[ht]
    \centering
    \includegraphics[width=1\linewidth]{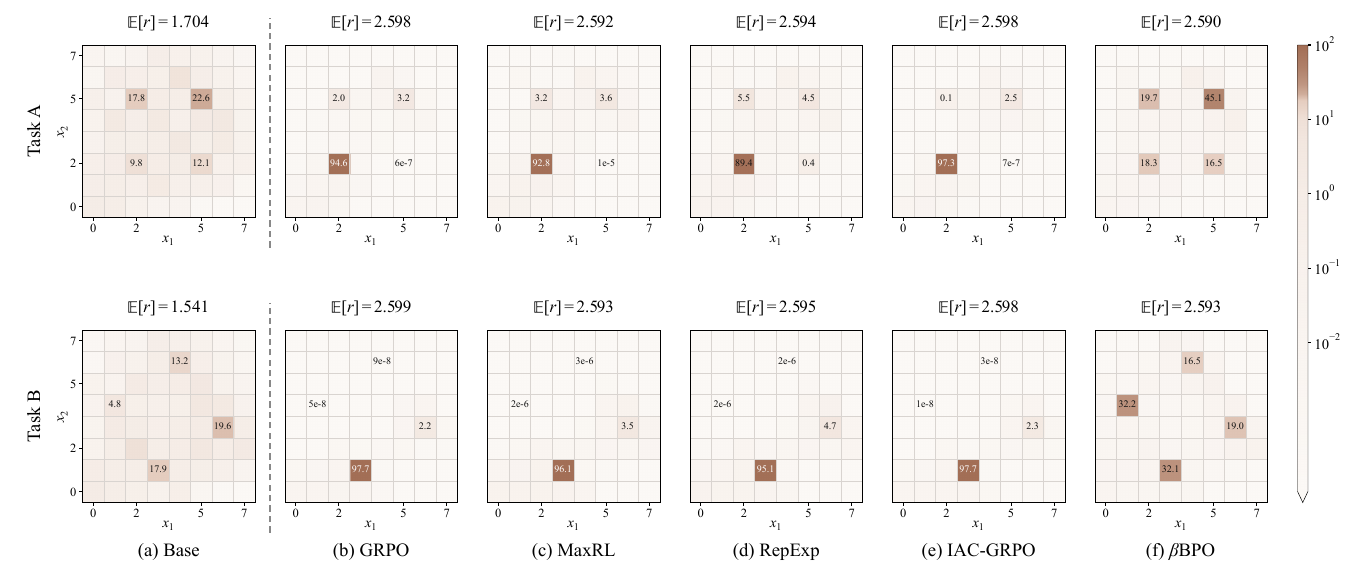}
    \caption{Terminal probability distributions of the states on the Hyper-grid experiment with $2$ tasks.
    \ouralgac{} achieves near-optimal expected reward, and preserves the peak probabilities in the base distribution simultaneously for both Task A and Task B.
    }
    \label{fig:hyper_dynamics_all_baselines_heat_2tasks}
    \vspace{-1.5em}
\end{figure}

\subsubsection{Group Ablation}
To investigate the effect of group size $G$ on the performance of our method, we conducted an ablation study on it.

\begin{figure}[t]
\centering
\begin{minipage}[t]{0.45\linewidth}
    \vspace{0pt}
    \centering
    {\small
    \setlength{\tabcolsep}{4pt}
    \begin{tabular}{@{}rrc@{}}
    \toprule
    $G$ & Learning rate & KL at 2.59 \\
    \midrule
    $8$       & $2.65 \times 10^{-6}$ & $1.39 \pm 0.29$ \\
    $16$      & $3.75 \times 10^{-6}$ & $0.83 \pm 0.29$ \\
    $32$      & $5.30 \times 10^{-6}$ & $0.77 \pm 0.25$ \\
    $64$      & $7.50 \times 10^{-6}$ & $0.69 \pm 0.22$ \\
    $128$     & $1.06 \times 10^{-5}$ & $0.62 \pm 0.15$ \\
    $256$     & $1.50 \times 10^{-5}$ & $0.61 \pm 0.17$ \\
    $512$     & $2.12 \times 10^{-5}$ & $0.58 \pm 0.13$ \\
    $1{,}024$ & $3 \times 10^{-5}$    & $0.59 \pm 0.14$ \\
    $2{,}048$ & $3 \times 10^{-5}$    & $0.62 \pm 0.15$ \\
    $4{,}096$ & $3 \times 10^{-5}$    & $0.58 \pm 0.10$ \\
    \bottomrule
    \end{tabular}\par
    }
    \captionof{table}{Ablation on $G$ in the HyperGrid experiment}
    \label{tab:ablation_G}
\end{minipage}\hfill%
\begin{minipage}[t]{0.53\linewidth}
    \vspace{0pt}
    \centering
    \includegraphics[width=0.85\linewidth]{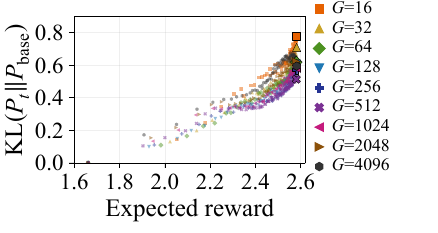}
    % \vspace{0.1pt}
    \caption{KL-divergence and expected reward during the training.}
    \label{fig:ablation_G}
\end{minipage}
\end{figure}

We vary the group size $G=2^{k}\cdot G_0,k=-7,-6,\ldots,2$, where $G_0=1024$ is used in the original setup. We also scale the learning rate as $lr=lr_0\cdot\sqrt{G/G_0}$ for $G<G_0$ so that smaller learning rate is used with smaller group size. We report the KL divergence when the expected reward reaches $2.59$ in Table~\ref{tab:ablation_G}, as well as the evolution of the KL-divergence v.s. the expected reward in Figure~\ref{fig:ablation_G}.

From Table~\ref{tab:ablation_G}, we observe that there exist a transition of the behaviours: when $G<128$, as $G$ increases, the KL-divergence decreases. When $G\ge 128$, the KL-divergence just fluctuates around the $0.60$ level. Both Table~\ref{tab:ablation_G} and Figure~\ref{fig:ablation_G} shows that increasing the group size has a diminishing effect on the improvement of KL-divergence.

\subsection{Further Details and Results on the Math Experiment}\label{app:exp_math}
\subsubsection{Experiments with Qwen3-8B}
\begin{figure}[htbp]
        \centering
        \includegraphics[width=\linewidth]{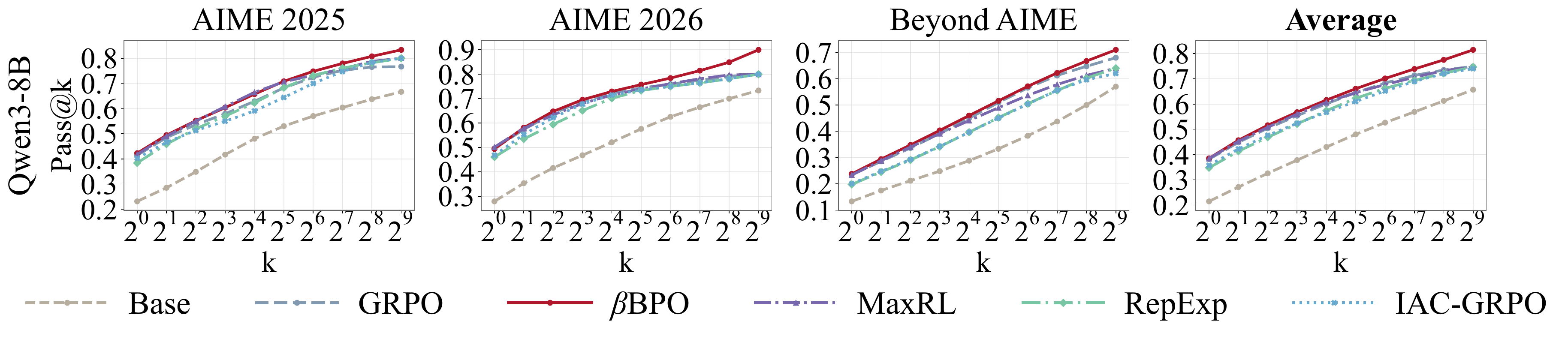}
    \caption{$\pass@k$ performance of Qwen3-8B on the test benchmarks. \ouralgac{} achieves better diversity performance compared to the baseline methods.}
    \label{fig:avg_aime_qwen3_8b}
\end{figure}

We further examine \ouralgac{} on a larger model: Qwen3-8B. The training configurations are the same as the one in Section~\ref{sec:exp}, but with rollout length $8192$.
We plot the results in Figure~\ref{fig:avg_aime_qwen3_8b}.
\ouralgac{} consistently achieves better performance compared to the baseline methods.
In particular, it improves the $\pass@512$ performance of the runner-up method from $74.9\%$ to $81.4\%$, a $+6.5$ absolute percentage point increment.
This further strengthens the efficacy of the principled diversity-preserving algorithmic design, inspired by the information projection of the $\beta$-Bregman divergences.

\subsubsection{Ablation on $\beta$}\label{app:ablation_beta}
\begin{figure}[htbp]
    \centering
    \begin{subfigure}[t]{0.35\linewidth}
        \centering
        \includegraphics[width=\linewidth]{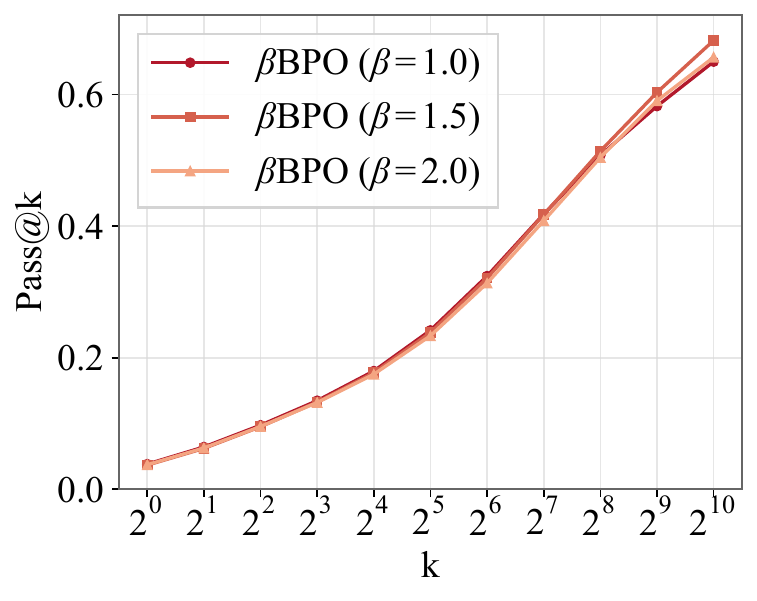}
        \caption{Qwen2.5-Math-1.5B}
        \label{fig:qwen2.5_beta_ablate}
    \end{subfigure}
    \hspace{0.1\linewidth}
    \begin{subfigure}[t]{0.35\linewidth}
        \centering
        \includegraphics[width=\linewidth]{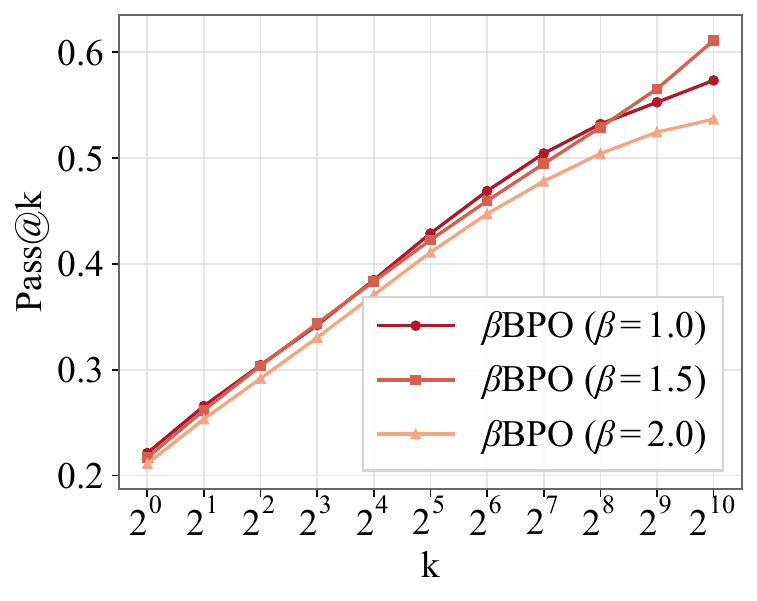}
        \caption{Qwen3-4B}
        \label{fig:qwen3_4b_beta_ablate}
    \end{subfigure}
    \caption{Ablation study on $\beta$ of \ouralgac{}. Our algorithm demonstrates good performance with $\beta\in\{1.0,1.5\}$.}
    \label{fig:beta_ablation}
\end{figure}

We carry out an ablation study on $\beta$ for the \ac{llm} post-training experiments. We choose $\beta\in\{1.0,1.5,2.0\}$ and follow the same experimental setup as in Section~\ref{sec:exp}. Figure~\ref{fig:beta_ablation} presents the evaluation results, which indicates $\beta\in\{1.0,1.5\}$ show great practical gains across the tested models.

We remark that while the theoretical derivation in Lemma~\ref{thm:limit} indicates larger $\beta$ put more emphasis on the diversity when reaching the limit, but these policies converge to the limit at different speed and the training stops after finite time during practical implementations. Therefore, an overly large $\beta$ may not yield a diversity-preserving policy. 
Our ablation study suggest $\beta\in\{1.0,1.5\}$ are good choices in practice.

\begin{figure}[htbp]
    \centering
    \begin{subfigure}[t]{0.35\linewidth}
        \centering
        \includegraphics[width=\linewidth]{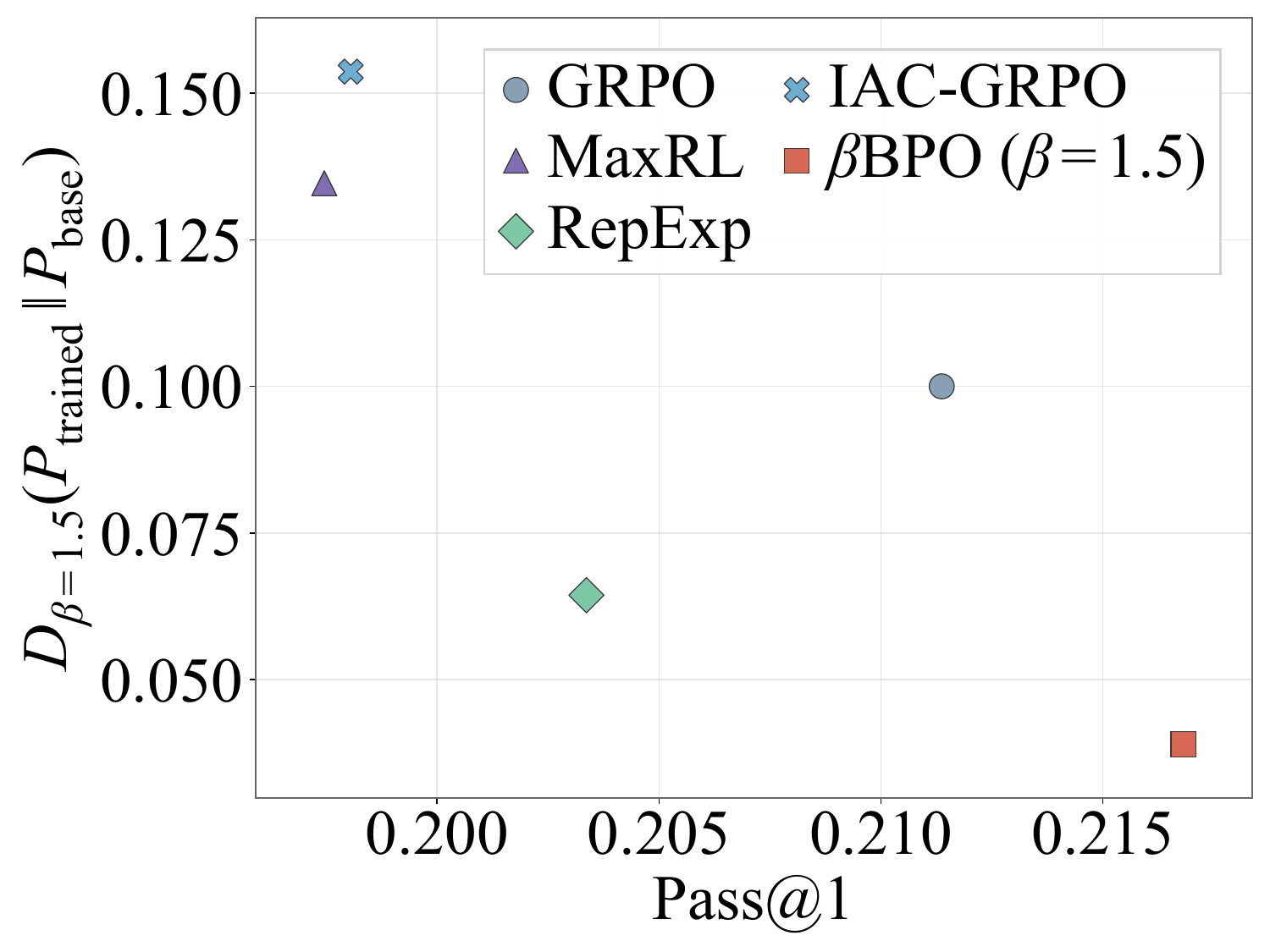}
        \caption{$\beta=1.5$}
        \label{fig:beta_1_5}
    \end{subfigure}
    \hspace{0.1\linewidth}
    \begin{subfigure}[t]{0.35\linewidth}
        \centering
        \includegraphics[width=\linewidth]{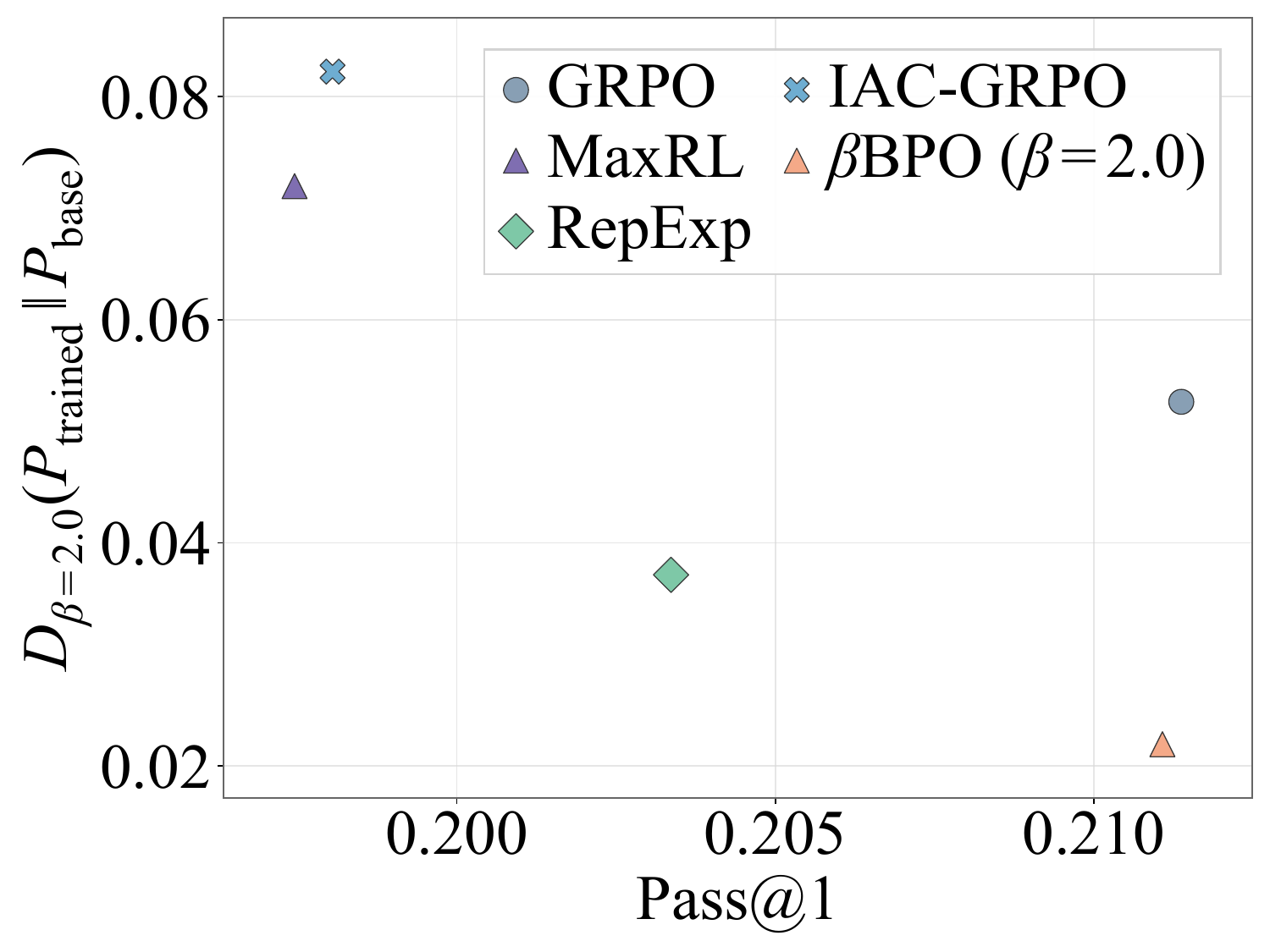}
        \caption{$\beta=2.0$}
        \label{fig:beta_2_0}
    \end{subfigure}
    \caption{$\beta$-Bregman divergence v.s. the expected reward of the trained Qwen3-4B models.}
    \label{fig:beta_vs_reward_ablation}
\end{figure}

In addition, we also report $\beta$-Bregman divergence v.s. the expected reward of the trained Qwen3-4B models in Figure~\ref{fig:beta_vs_reward_ablation}, with the KL-divergence replaced by $\beta$-Bregman divergence.
It shows that \ouralgac{} still achieves the Pareto-frontier of the divergence and expected reward.

\subsubsection{Influence of the Entropy Regularizer}
\begin{figure}[ht]
        \centering
        \includegraphics[width=\linewidth]{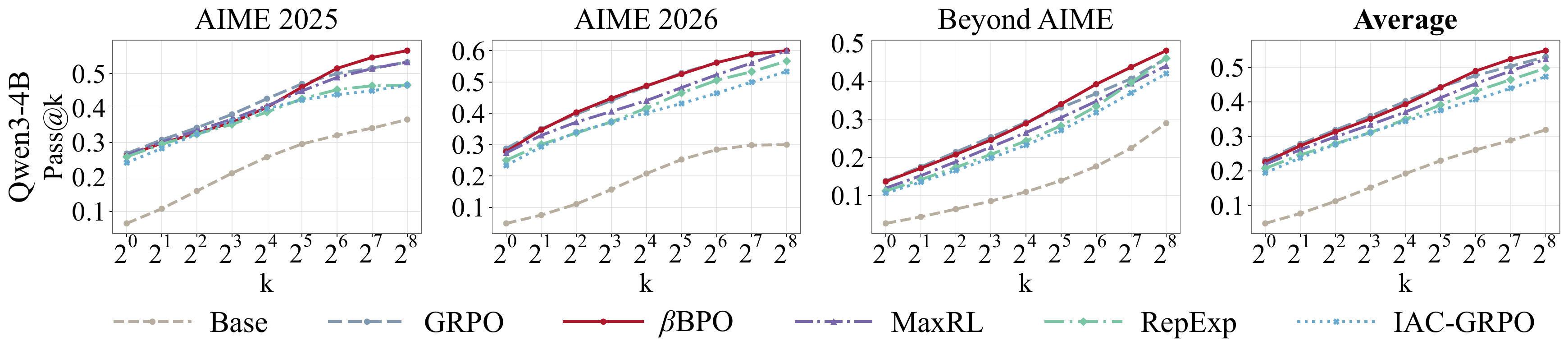}
    \caption{$\pass@k$ performance of Qwen3-4B on the test benchmarks with entropy regularizer enabled. \ouralgac{} still demonstrate better improvement compared to the baselines.}
    \label{fig:avg_aime_qwen3_4b_we}
\end{figure}

In Section~\ref{sec:exp}, we follow the widely used RL configurations where the entropy regularizer is not enabled~\citep{he2025justrl}.
As the entropy regularizer can encourage exploration and helps to maintain the diversity in the output,
we examine \ouralgac{} with it. 
Specifically, we add an entropy regularizer $-\lambda_{\textrm{ent}}\bar H_\theta(x,y)$, to the expected reward objective of each method, where the entropy coefficient $\lambda_{\textrm{ent}}$ controls the intensity of the regularizer and is set to be $0.001$ following the common practice, and the average entropy of a response $y$ is defined as
\begin{align}\label{equ:entropy}
 &\bar H_\theta(x,y)
    =
    \frac{1}{|y|}
    \sum_{{s}=1}^{|y|}
    {H_\theta^{\mathrm{tok}}(x,y_{<s})},
    \\ &
    \quad\mbox{where}\quad
    H_\theta^{\mathrm{tok}}(x,{y_{<s}})
    =
    -\sum_{v\in\calX}
    \pi_\theta(v\mid x,{y_{<s}})
    \log \pi_\theta(v\mid x,{y_{<s}}).
\end{align}
Figure~\ref{fig:avg_aime_qwen3_4b_we} presents our result.
Most methods show some improvement compared to the results without the entropy regularizer. In particular, \ouralgac{} demonstrate good performance compared to the baselines in $\pass@256$, and also better performance compared to the setup without the entropy regularizer.

\subsubsection{Details of the Hidden State}

For the LLM post-training, we construct the hidden state by the approach of RexExp~\citep{tuyls2026representationbasedexplorationlanguagemodels}.

We elaborate their approach here for completeness: given a query $x$, $G$ responses $\{y_g\}_{g=1}^G$ are generated. 
We save $\tilh_{s,g}$, the hidden state of the $s$-th token of $y_g$.
As $\tilh_{s,g}$ has large dimension, \citet{tuyls2026representationbasedexplorationlanguagemodels} adopts a random matrix projection which turn $\tilh_{s,g}$ into a smaller vector $\hath_{s,g}$.
The representation of the response $y_g$ is the centered aggregated hidden state:
\begin{align}
    h_g=\frac{1}{|y_g|}\sum_{s=1}^{|y_g|}\hath_{s,g} - \bar{h},
    \quad\mbox{where}\quad
    \bar{h} = \frac{1}{G}\sum_{g=1}^G\frac{1}{|y_g|}\sum_{s=1}^{|y_g|}\hath_{s,g}.
\end{align}

We remark that the quality of the representation can influence the final performance. There are other construction approaches, but we choose the one from \citet{tuyls2026representationbasedexplorationlanguagemodels} as it shares similar goal and has proven to be effective.
In addition, our experiments in Figure~\ref{fig:avg_aime} and~\ref{fig:avg_aime_qwen3_8b} suggest larger models produce more reliable representations with the same construction method, as the models demonstrate more evident improvement as the size grows.

\subsection{Additional Experiments on the HypoSpace Benchmark}\label{app:hypospace}
We conduct another experiment on HypoSpace~\citep{chen2026hypospace}, which is adopted by IPS-GRPO~\citep{sinha2026expected}. The result is consistent with our claim: \ouralgac{} is able to keep a good diversity or coverage at matched accuracy.

\begin{itemize}[leftmargin=*]
    \item Benchmark introduction: HypoSpace contains 139 training data and 139 testing data spanning 3 tasks, including 50 for causal inference, 50 for 3D reconstruction, and 39 from boolean interaction. 
    \item Training setup: Qwen3-4B is adopted and trained for 2 epochs, with batch size 128 consisting of 16 rollouts from each of the 8 prompts. The reward is binary and the learning rate is 1e-6 and 3 random seeds are used.
    \item Evaluation: For each test question, 64 responses are sampled. We report average accuracy (pass@1) and coverage across all 139 questions, where the coverage of a single prompt is defined as 
    $$\mbox{Coverage} = \frac{\mbox{number of different valid answers appeared in 64 responses}}{\mbox{number of all possible valid answers}}$$
\end{itemize}

We present the result in Table~\ref{tab:accuracy_coverage}, which shows that \ouralgac{} achieves \textbf{a good coverage and accuracy at the same time}.
This additional experiment provides further empirical validation of the proposed \ouralgac{} method.
\begin{table}[t]
    \centering
    \small
    \setlength{\tabcolsep}{4pt}
    \begin{tabular}{@{}lcc@{}}
        \toprule
        \textbf{Method} & \textbf{Accuracy} & \textbf{Coverage} \\
        \midrule
        GRPO          & $0.59\pm0.15$ & $0.36\pm0.08$ \\
        MaxRL         & $0.79\pm0.03$ & $\mathbf{0.45\pm0.03}$ \\
        RepExp        & $0.67\pm0.06$ & $0.40\pm0.06$ \\
        IAC-GRPO      & $0.60\pm0.07$ & $0.32\pm0.02$ \\
        \textbf{\ouralgac{}} 
                      & $\mathbf{0.83\pm0.03}$ 
                      & $\mathbf{0.45\pm0.01}$ \\
        \bottomrule
    \end{tabular}
    \caption{Comparison of accuracy and coverage across different methods. Results are reported as mean $\pm$ standard deviation.}
    \label{tab:accuracy_coverage}
\end{table}

\section{Proofs of Main Results}\label{app:proof_main}

\subsection{Proof of Proposition~\ref{prop:kl_chain}}
\begin{proof}[Proof of Proposition~\ref{prop:kl_chain}]
As we are considering the softmax policy, all actions have positive probability at finite time.
By the definition of KL-divergence,
\begin{align}
    \KL(\pi\|\pi^0) = \sum_{i\in\calA}\pi_i\log\frac{\pi_i}{\pi_i^0}
    =\sum_{i\in\calC}\pi_i\log\frac{\pi_i}{\pi_i^0} + \sum_{i\in\calB}\pi_i\log\frac{\pi_i}{\pi_i^0}.
\end{align}
For the correct set $\calC$,
\begin{align}
 \sum_{i\in\calC}\pi_i\log\frac{\pi_i}{\pi_i^0}
 =\sum_{i\in\calC}q\rho_i
 \log\frac{q\rho_i}{q_0\rho_i^0}
 =q\log\frac {q}{q_0}+q\KL(\rho\|\rho^0).
\end{align}
Similarly on $\B$, we have
\begin{align}
    \sum_{i\in\calB}\pi_i\log\frac{\pi_i}{\pi_i^0}
    =(1-q)\log\frac{1-q}{1-q_0}+(1-q)\KL(\sigma\|\sigma^0).
\end{align}
Together, it yields
\begin{align}
    \KL(\pi\|\pi^0) =
    {\operatorname{kl}}(q\|q_0)
    +q\KL(\rho\|\rho^0)
    +(1-q)\KL(\sigma\|\sigma^0).
\end{align}
This indicates that for any policy $\pi\in\{\pi{\in\DeltaK}:\pi(\calC)=q\}$, the one that attains the minimum divergence $\KL(\pi\|\pi^0)$ needs to satisfy $\rho_i=\rho_i^0$ and $\sigma_j=\sigma_j^0$ for $i\in\calC,j\in\calB$. Consequently, for a fixed $q\in(0,1)$, ${\pi^{\KL,q}}=\argmin_{\pi{\in\DeltaK}:\,\pi(\C)=q}\KL(\pi\|\pi^0)$ is unique and satisfies
\begin{align}
  {\pi_i^{\KL,q}}=\frac{q}{q_0}\pi_i^0\quad \mbox{for } i\in\calC,
  \qquad
  {\pi_j^{\KL,q}}=\frac{1-q}{1-q_0}\pi_j^0\quad \mbox{for } j\in\calB.
\end{align}
The same identity for zero coordinates follows by continuity under the convention above.
\end{proof}

\subsection{Proof of Lemma~\ref{lem:grpo_fails}}
\begin{proof}[Proof of Lemma~\ref{lem:grpo_fails}]
In the binary reward model, according to Lemma~\ref{lem:grad_grpo}, we obtain 
\begin{align}\label{eq:standard-binary-flow}
  {\dot z_i(\tau)}={\pi_i(\tau)}(1-{q(\tau)})\quad\mbox{for }i\in\calC,
  \qquad
  {\dot z_j(\tau)}=-{\pi_j(\tau)}{q(\tau)}\quad\mbox{for }j\in\calB.
\end{align}
Under the gradient flow ${\dot z(\tau)}=\xi({z(\tau)})$, for any two $i,j\in\calC$,
\begin{align}
    \frac{d}{d{\tau}}\log\frac{{\pi_i(\tau)}}{{\pi_j(\tau)}}
      ={\dot z_i(\tau)}-{\dot z_j(\tau)}
      =(1-{q(\tau)})({\pi_i(\tau)}-{\pi_j(\tau)}).
\end{align}
Similarly, for two $i,j\in\calB$,
\begin{align}
    \frac{d}{d{\tau}}\log\frac{{\pi_i(\tau)}}{{\pi_j(\tau)}}
      ={\dot z_i(\tau)}-{\dot z_j(\tau)}
      =-{q(\tau)}({\pi_i(\tau)}-{\pi_j(\tau)}).
\end{align}

Because \eqref{eq:population-component} is ordinary gradient ascent on ${\Jtab}$,
\begin{align}  \label{eq:grpo-reward-monotone}
  \frac{d}{d{\tau}}{\Jtab}({\pi(\tau)})
  =\nabla_z{\Jtab}({\pi(\tau)})^\top {\dot z(\tau)}=\|\nabla_z{\Jtab}({\pi(\tau)})\|_2^2>0
\end{align}
for a nondegenerate binary problem at an interior policy.  Hence the GRPO trajectory can be parameterized by its strictly increasing matched accuracy ${q(\tau)}$.

Therefore, if there exist a correct action pair $(i,j)$ with unequal initial probabilities, i.e., ${\pi_i(0)}>{\pi_j(0)}$, we have 
\begin{align}
    \frac{d}{d{\tau}}\log\frac{{\pi_i(\tau)}}{{\pi_j(\tau)}}
      =(1-{q(\tau)})({\pi_i(\tau)}-{\pi_j(\tau)})>0.
\end{align}
We claim that $\frac{d}{d{\tau}}\log\frac{{\pi_i(\tau)}}{{\pi_j(\tau)}}>0$ for all ${\tau}$, as long as ${q(\tau)}\in(0,1)$ and the policy is still an interior policy.
If not, denote ${\delta_{ij}(\tau)}=\log\frac{{\pi_i(\tau)}}{{\pi_j(\tau)}}$ and ${\tau_\star}=\inf\{{\tau'}\geq 0:{\delta_{ij}(\tau')}=0\}$. Because ${\delta_{ij}(0)}>0 $ and by the continuity of the softmax policy, ${\tau_\star>0}$. 
If ${\tau_\star}<\infty$, then ${\delta_{ij}(\tau)}>0$ for all ${\tau}\in(0,{\tau_\star})$ and 
\begin{align}
    {\delta_{ij}(\tau_\star)} -{\delta_{ij}(0)}
    =
    \int_0^{{\tau_\star}} \frac{d}{d{\tau'}}\log\frac{{\pi_i(\tau')}}{{\pi_j(\tau')}} \rmd {\tau'}
    =
    \int_0^{{\tau_\star}} (1-{q(\tau')}){\bigl({\pi_i(\tau')}-{\pi_j(\tau')}\bigr)}\rmd {\tau'}
    >0.
\end{align}
This contradicts with ${\delta_{ij}(\tau_\star)=0<\delta_{ij}(0)}$.
Therefore, ${\delta_{ij}(\tau)}>0$ for all ${\tau}$ and therefore, 
${\delta_{ij}(\tau)} >{\delta_{ij}(0)}$ ${\text{for }\tau>0}$, i.e., 
\begin{align}
    \frac{{\pi_i(\tau)}}{{\pi_j(\tau)}}
    >
    \frac{{\pi_i(0)}}{{\pi_j(0)}}.
\end{align}
As the ratio between two correct actions are not maintained during GRPO training, thus, the policy trained via GRPO is not the information projection induced by the KL-divergence by Proposition~\ref{prop:kl_chain}: ${\pi(\tau)} \notin \argmin_{\pi\in \calM_{{\Jtab}({\pi(\tau)})}}\KL(\pi\|\pi^0).$

\end{proof}

\subsection{Proof of Theorem~\ref{thm:projection-flow}}

\begin{proof}[Proof of Theorem~\ref{thm:projection-flow}]
Fix an open interval on which $\mathcal S_\beta(\tau)=\mathcal S$ is constant. Recall that $\nu_\beta(\tau)$ denote the multiplier of the simplex-normalization constraint in the active-coordinate KKT system. Thus, by \eqref{eq:beta-closed-form-branches}
\begin{equation*}
  \chi_\beta(\pi_{\beta,i}(\tau))-\chi_\beta(\pi_i^0)
  =\tau r_i-\nu_\beta(\tau),
  \qquad i\in\mathcal S.
\end{equation*}
Differentiating gives
\begin{equation*}
  \dot\pi_{\beta,i}(\tau)
  =\pi_{\beta,i}(\tau)^{2-\beta}
   \bigl(r_i-\dot\nu_\beta(\tau)\bigr).
\end{equation*}
Since $\sum_{i\in\mathcal S}\dot\pi_{\beta,i}(\tau)=0$,
\begin{equation}
  \dot\nu_\beta(\tau)
  =
  \frac{\sum_{i\in\mathcal S}
        \pi_{\beta,i}(\tau)^{2-\beta}r_i}
       {\sum_{i\in\mathcal S}
        \pi_{\beta,i}(\tau)^{2-\beta}}
  =b_\beta(\pi_\beta(\tau)).
  \label{eq:normalizer-slope}
\end{equation}

For $z_{\beta,i}$, note that the ${\text{face-restricted}}$ softmax Jacobian on the active coordinates satisfies
\begin{equation*}
  \frac{\partial \pi_i}{\partial {z_{\beta,j}}}
  =\pi_i({\indic}\{i=j\}-\pi_j),
  \quad\mbox{for } i,j\in {\Sbeta(\tau)}.
\end{equation*}
Therefore, for the logit of the active coordinate, we have
\begin{equation*}
  {\dot \pi_{\beta,i}(\tau)}
  ={\pi_{\beta,i}(\tau)}\big({\dot z_{\beta,i}(\tau)}-\sum_{j\in {\Sbeta(\tau)}}{\pi_{\beta,j}(\tau)}{\dot z_{\beta,j}(\tau)}\big)
  =({\pi_{\beta,i}(\tau)})^{2-\beta}\bigl(r_i-{b_\beta(}{\pibpath(\tau)}{)}\bigr)
\end{equation*}
which further yields
\begin{equation*}
  {\dot z_{\beta,i}(\tau)}-\sum_{j\in {\Sbeta(\tau)}}{\pi_{\beta,j}(\tau)}{\dot z_{\beta,j}(\tau)}
  =({\pi_{\beta,i}(\tau)})^{1-\beta}\bigl(r_i-{b_\beta(}{\pibpath(\tau)}{)}\bigr)
\end{equation*}
As adding the same scalar ${\gamma(\tau)}$ to every active ${\dot z_{\beta,i}(\tau)}$ does not change the softmax policy velocity, the general logit representative is
\begin{equation*}
  {\dot z_{\beta,i}(\tau)}=({\pi_{\beta,i}(\tau)})^{1-\beta}\bigl(r_i-{b_\beta(}{\pibpath(\tau)}{)}\bigr)+{\gamma(\tau)}.
\end{equation*}
We choose the representative ${\gamma(\tau)}=0$, which gives the final $z_{\beta,i}$ in \eqref{eq:beta-policy-flow}.

For the equivalent tangent-space characterization, the first-order condition on each active coordinate is
\begin{equation*}
  {r_i-({\pi_{\beta,i}(\tau)})^{\beta-2}v_i-\lambda_{\mathrm{tan}}=0,
  \qquad i\in\Sbeta(\tau).}
\end{equation*}
Together with $\sum_{i\in\Sbeta(\tau)}v_i=0$, this gives
\begin{equation*}
  {\lambda_{\mathrm{tan}}=b_\beta({\pibpath(\tau)}),
  \qquad
  v_i=({\pi_{\beta,i}(\tau)})^{2-\beta}
  \bigl(r_i-b_\beta({\pibpath(\tau)})\bigr)={\dot\pi_{\beta,i}(\tau)},}
\end{equation*}
which proves~\eqref{eq:beta-steepest-flow}.

\end{proof}

\subsection{Proof of Proposition~\ref{prop:matched-reward}}
\begin{proof}[Proof of Proposition~\ref{prop:matched-reward}]

The optimality in~\eqref{eq:beta-projection-path} implies that for every $\pi\in\DeltaK$,
\begin{equation}\label{eq:supporting-inequality}
  \rmD_\beta(\pi\|\pi^0)-\rmD_\beta({\pibpath(\tau)}\|\pi^0)
  \ge
  {\tau}\big[{\Jtab}(\pi)-{\Jtab}({\pibpath(\tau)})\big].
\end{equation}
On the equality, the right-hand side is zero. 
On the superlevel set, it is nonnegative because ${\tau}\ge0$.
Therefore, the projection flow gives the information projection on the set $\{\pi:{\Jtab}(\pi)\geq {\Jtab}({\pibpath(\tau)})\}$, which achieves the minimum $\beta$-Bregman divergence with respect to the base policy.
Uniqueness follows from the strict convexity of $\rmD_\beta(\cdot\|\pi^0)$ on the convex reward slice and superlevel set.
\end{proof}

\subsection{Proof of Proposition~\ref{prop:empirical-beta-flow}}
\begin{proof}[Proof of Proposition~\ref{prop:empirical-beta-flow}]
Fix an iteration $t$. Grouping all sample occurrences over $i\in\widehat{\mathcal S}_t$ in the baseline gives
\begin{equation*}
  {\sum_{g=1}^G\widehat\pi_{t,a_{t,g}}^{1-\beta}r_{t,g}
  =G\sum_{i\in\widehat{\mathcal S}_t}\widehat\pi_{t,i}^{\,2-\beta}r_i},
\end{equation*}
and similarly,
\begin{align}
    {\sum_{g=1}^G\widehat\pi_{t,a_{t,g}}^{1-\beta}
    =G\sum_{i\in\widehat{\mathcal S}_t}\widehat\pi_{t,i}^{2-\beta}}.
\end{align}
This yields the baseline ${\widehat b_{\beta,t}}$. Grouping the logit increments instead gives
\begin{equation*}
  \frac{1}{G}\sum_{g:{a_{t,g}}=i}
  {\widehat{\pi}_{t,i}}^{-\beta}(r_i-{\widehat b_{\beta,t}})
  ={\widehat{\pi}_{t,i}}^{\,1-\beta}(r_i-{\widehat b_{\beta,t}}),
\end{equation*}
which proves the statement of ${\widehat g_{\beta,t,i}}$.
These updates precisely follow the update in Theorem~\ref{thm:projection-flow}.
\end{proof}

\section{Supporting Lemmas}

\subsection{The effect of the standard deviation}
In the single-context tabular model and binary reward case, each action
represents one complete response. We show that the standard-deviation normalization used by vanilla GRPO changes only the speed of the expected gradient flow, rather than its trajectory. 
As the objective is equivalent to Dr. GRPO when the standard deviation is absent in the single-context tabular model, this comparison is also a comparison between GRPO and Dr. GRPO.
We formalize this relationship below.
\begin{lemma}\label{lem:grpo-drgrpo-equivalence}
Consider the single-context tabular model with nonempty correct and incorrect action sets
$
    \mathcal C=\{i:r_i=1\},\mathcal B=\{i:r_i=0\}.
$
At iteration $t$, let
$$
    q_t=\sum_{i\in\mathcal C}\pi_{t,i}\in(0,1),
    \qquad
    N_t=\sum_{g=1}^G r_{t,g}.
$$
Then $N_t\mid z_t\sim\operatorname{Binomial}(G,q_t)$. Denote the fresh-gradient estimator of Dr.\ GRPO as
$$
    \widehat\xi_t^{\mathrm{Dr}}
    =
    \frac1G\sum_{g=1}^G
    (r_{t,g}-\widehat b_t)
    \nabla_z\log\pi_{a_{t,g}}(z)
    \big|_{z=z_t},
    \qquad
    \widehat b_t=\frac1G\sum_{g=1}^G r_{t,g}.
$$
Define the corresponding vanilla-GRPO estimator by
$$
    \widehat\xi_t^{\mathrm{GRPO}}
    =
    \begin{cases}
    \displaystyle
    \frac1G\sum_{g=1}^G
    \frac{r_{t,g}-\widehat b_t}{\widehat s_t}
    \nabla_z\log\pi_{a_{t,g}}(z)
    \big|_{z=z_t},
    & \widehat s_t>0,\\[1.2ex]
    0,
    & \widehat s_t=0,
    \end{cases}
$$
where
$$
    \widehat s_t
    =
    \left(
        \frac1G\sum_{g=1}^G
        (r_{t,g}-\widehat b_t)^2
    \right)^{1/2}.
$$
Denote the population mean-centered score gradient as
$$
    \xi(z)
    =
    \mathbb E_{a\sim\pi(z)}
    \left[
        \bigl(r_a-J(\pi(z))\bigr)
        \nabla_z\log\pi_a(z)
    \right]
$$
Then
\begin{align}
    \mathbb E\!\left[
        \widehat\xi_t^{\mathrm{Dr}}
        \mid z_t
    \right]
    &=
    \frac{G-1}{G}\,\xi(z_t),
    \label{eq:expected-drgrpo-gradient}\\
    \mathbb E\!\left[
        \widehat\xi_t^{\mathrm{GRPO}}
        \mid z_t
    \right]
    &=
    \kappa_G(q_t)\,\xi(z_t),
    \label{eq:expected-vanilla-grpo-gradient}
\end{align}
where
$$
    \kappa_G(q)
    =
    \frac{
        \mathbb E_{N\sim\operatorname{Binomial}(G,q)}
        \left[
            \sqrt{N(G-N)}\,
            \mathbf 1\{0<N<G\}
        \right]
    }{
        Gq(1-q)
    }
    >0.
$$
Consequently, the expected gradient flows of vanilla GRPO and mean-centered Dr.\ GRPO trace the same trajectories in policy space, up to a strictly increasing, state-dependent reparameterization of time.
\end{lemma}

\begin{proof}
For Dr.\ GRPO, exchangeability of the i.i.d. samples gives
\begin{align}
    \mathbb E[
        \widehat\xi_t^{\mathrm{Dr}}
        \mid z_t]
    &=
    \mathbb E\left[
        (r_{t,1}-\widehat b_t)
        \nabla_z\log\pi_{a_{t,1}}(z_t)
        \,\middle|\,z_t
    \right].
\end{align}
The terms in $\widehat b_t$ involving $r_{t,2},\ldots,r_{t,G}$ vanish because they are independent of $a_{t,1}$ and
$$
    \mathbb E_{a\sim\pi_t}
    [\nabla_z\log\pi_a(z_t)]=0.
$$
It follows that
$$
    \mathbb E[
        \widehat\xi_t^{\mathrm{Dr}}
        \mid z_t]
    =
    \frac{G-1}{G}
    \mathbb E_{a\sim\pi_t}
    \left[
        r_a\nabla_z\log\pi_a(z_t)
    \right]
    =
    \frac{G-1}{G}\xi(z_t),
$$
which proves~\eqref{eq:expected-drgrpo-gradient}.

We next consider vanilla GRPO. Conditional on $N_t=n$ with $0<n<G$, binary rewards give
$$
    \widehat b_t=\frac nG,
    \qquad
    \widehat s_t=\frac{\sqrt{n(G-n)}}{G}.
$$
Hence the normalized advantage equals
$$
    \sqrt{\frac{G-n}{n}}
    \quad\text{for a correct action},
    \qquad
    -\sqrt{\frac{n}{G-n}}
    \quad\text{for an incorrect action}.
$$
The normalized advantages sum to zero. Therefore, using
$$
    \nabla_{z_i}\log\pi_a(z_t)
    =\mathbf 1\{a=i\}-\pi_{t,i},
$$
the common term involving $-\pi_{t,i}$ cancels.

For $i\in\mathcal C$, let
$$
    N_{t,i}=\sum_{g=1}^G
    \mathbf 1\{a_{t,g}=i\}.
$$
Conditional on $N_t=n$,
$$
    \mathbb E[N_{t,i}\mid N_t=n,z_t]
    =
    n\frac{\pi_{t,i}}{q_t}.
$$
It follows that
\begin{align}
    \mathbb E[
        \widehat\xi_{t,i}^{\mathrm{GRPO}}
        \mid N_t=n,z_t]
    =
    \frac{\pi_{t,i}}{Gq_t}\sqrt{n(G-n)}
    =
    \frac{\sqrt{n(G-n)}}{Gq_t(1-q_t)}
    \,\xi_i(z_t),
\end{align}
where $ \xi_i(z_t)=\pi_{t,i}(1-q_t)$ for $i\in\calC$. Similarly, for $j\in\mathcal B$,
$$
    \mathbb E[
        \widehat\xi_{t,j}^{\mathrm{GRPO}}
        \mid N_t=n,z_t]
    =
    -\frac{\pi_{t,j}}{G(1-q_t)}
    \sqrt{n(G-n)}
    =
    \frac{\sqrt{n(G-n)}}{Gq_t(1-q_t)}
    \,\xi_j(z_t),
$$
where $\xi_j(z_t)=-\pi_{t,j}q_t$ for $j\in\mathcal B$.
When $N_t\in\{0,G\}$, one has $\widehat s_t=0$, and the estimator is zero by convention. Averaging over $N_t\mid z_t\sim\operatorname{Binomial}(G,q_t)$ proves~\eqref{eq:expected-vanilla-grpo-gradient}. Since $q_t\in(0,1)$ and $G\ge2$, the event $0<N_t<G$ has positive probability, so $\kappa_G(q_t)>0$.

Thus, the two expected vector fields are positive scalar multiples of the same population field $\xi$. Multiplication by a positive, state-dependent scalar changes only the speed along a trajectory, not the trajectory itself.
\end{proof}

\subsection{Closed-form $\beta$-Projection Path}

\begin{lemma}[Closed-form $\beta$-Projection Path]\label{lem:beta-closed-form}
For every $\beta\in\bbR$ and ${\tau}\ge0$, the maximizer in~\eqref{eq:beta-projection-path} exists and is unique.  In the unified dual notation it is {given for each $i\in[K]$ by}
\begin{align}  \label{eq:beta-closed-form}
    &{\pi_{\beta,i}(\tau)}
      ={\mathcal E_\beta}\!\left(
          \chi_\beta({\pi_i^0})+{\tau}r_i-{\nu_\beta(\tau)}\right),
\end{align}
where ${\nu_\beta(\tau)}$ is the unique scalar that normalizes the distribution and 
\begin{align} 
    \chi_\beta(x)=
      \begin{cases}
        \dfrac{x^{\beta-1}-1}{\beta-1},&\beta\ne1,\\[1ex]
        \log x,&\beta=1,
      \end{cases}
      \quad
      {\mathcal E_\beta}(y)=
      \begin{cases}
        [1+(\beta-1)y]_+^{1/(\beta-1)},&\beta>1,\\
        e^y,&\beta=1,\\
        [1+(\beta-1)y]^{1/(\beta-1)},&\beta<1,
      \end{cases}
\end{align}
The domain of $\chi_\beta(x)$ is $x>0$. Moreover, $[x]_+=\max\{x,0\}$. For $\beta<1$, $\mathcal E_\beta{(y)}$ is real-valued on $\{y:1+(\beta-1)y>0\}$.
Specifically, for $\beta\neq 1$,
\begin{align}
  {\pi_{\beta,i}(\tau)}
  =\begin{cases}
  \left[({\pi_i^0})^{\beta-1}
    +(\beta-1)({\tau}r_i-{\nu_\beta(\tau)})\right]_+^{1/(\beta-1)},
       &\beta>1,\\[1ex]
  \left[({\pi_i^0})^{\beta-1}
    +(\beta-1)({\tau}r_i-{\nu_\beta(\tau)})\right]^{1/(\beta-1)},
       &\beta<1,
  \end{cases}
  \label{eq:beta-closed-form-branches}
\end{align}
where every bracket in the $\beta<1$ branch is strictly positive.  At
$\beta=1$,
\begin{align}\label{eq:beta-kl-path}
  {\pi_{1,i}(\tau)}=\frac{{\pi_i^0}e^{{\tau}r_i}}{\sum_j{\pi_j^0}e^{{\tau}r_j}}.
\end{align}
\end{lemma}

\begin{proof}[Proof of Lemma~\ref {lem:beta-closed-form}]
Recall the projection path: 
\begin{equation}
  {\pi_\beta(\tau)}
  =\argmax_{\pi\in\DeltaK}
   \big\{{\tau}{\Jtab}(\pi)-\rm\rmD_\beta(\pi\|\pi^0)\big\}.
\end{equation}

For $\beta>0$, the divergence is finite on the compact probability simplex $\Delta_K$. 
For $\beta\le0$, it tends to $+\infty$ at the boundary, so the objective tends to $-\infty$ there and its upper level sets are compact subsets of the interior. 
By the continuity of the objective function and the set is compact, the existence of the maximum point can be obtained.

By the definition of $\beta$-Bregman divergence in \eqref{eq:beta-divergence}, we have $\nabla^2_\pi\rm\rmD_\beta(\pi\|\pi^\prime)\succ0$ ${\text{on the interior of its effective domain (or on the active coordinates)}}$, so the objective function is strictly concave on its effective domain, hence the maximizer is unique.

\begin{itemize}[leftmargin=1em,parsep=0pt,topsep=0pt]
    \item On every positive coordinate, the KKT condition gives
        \begin{align}\label{eq:beta-kkt-active}
          \chi_\beta({\pi_{\beta,i}(\tau)})-\chi_\beta({\pi_i^0})={\tau}r_i-{\nu_\beta(\tau)}.
        \end{align}
        
    \item For $\beta>1$, complementary slackness gives the positive part    in~\eqref{eq:beta-closed-form-branches}.  Its normalizing sum is continuous and nonincreasing in ${\nu_{\beta}(\tau)}$, strictly decreasing while positive, and ranges from $+\infty$ to zero. 
    
    \item For $\beta<1$, the divergence regularizer becomes steep when $0<\beta<1$ and becomes a barrier that forces every coordinate to be positive when $\beta\le0$. 
    Denote
    \begin{align*}
      {\nu_{\beta,\min}(\tau)}=\max_i\left\{{\tau}r_i+\frac{({\pi_i^0})^{\beta-1}}{{\beta-1}}\right\}.
    \end{align*}
    For ${\nu_{\beta}(\tau)}>{\nu_{\beta,\min}(\tau)}$ all brackets in~\eqref{eq:beta-closed-form-branches} are positive, and it decreases continuously from $+\infty$ as ${\nu_{\beta}(\tau)}\downarrow {\nu_{\beta,\min}(\tau)}$ to zero as ${\nu_{\beta}(\tau)}\to\infty$.  This proves the existence and uniqueness of the normalizer in every non-KL case.  
    
    \item At $\beta=1$, direct normalization of \eqref{eq:beta-kkt-active} gives~\eqref{eq:beta-kl-path}.
\end{itemize}
\end{proof}

\subsection{Properties of $\beta$-Bregman Information Projection}

\begin{lemma}[Reward-optimal limit for all real orders]\label{thm:limit}
Let $r_\star=\max_{i\in[K]}r_i$ and $\A_\star=\{i\in[K]:r_i=r_\star\}$.  For $\beta\ne1$, let $a_\beta^\star\ge0$ be the unique solution of
\begin{equation}\label{eq:limit-normalizer}
  \sum_{i\in\A_\star}
  \bigg[(\pi_i^0)^{\beta-1}+(\beta-1)a_\beta^\star\bigg]^{1/(\beta-1)}=1,
\end{equation}
where the brackets are required to be strictly positive when $\beta<1$.
Then, for every $\beta\in\bbR$, $\pi_\beta(\tau)\to\pi_\beta^\infty$ with
\begin{equation}
  \pi_{\beta,i}^\infty
  =\begin{cases}
    \left[(\pi_i^0)^{\beta-1}
          +(\beta-1)a_\beta^\star\right]^{1/(\beta-1)},
      &i\in\A_\star,\ \beta\ne1,\\[1ex]
    \pi_i^0/\pi^0(\A_\star),
      &i\in\A_\star,\ \beta=1,\\
    0,&i\notin\A_\star.
  \end{cases}
  \label{eq:beta-limit}
\end{equation}
$\bullet$ If $\A_\star=\A$, then $a_\beta^\star=0$ for $\beta\ne1$ and $\pi_\beta(\tau)=\pi^0$ for all $\beta$ and $\tau$.  

\noindent
$\bullet$ If $\A_\star\ne\A$ and $\beta>1$, the limit is reached at
\begin{equation}\label{eq:finite-terminal-time}
  \tau_\star(\beta)
  =\max_{j\notin\A_\star}
    \frac{(\pi_j^0)^{\beta-1}+(\beta-1)a_\beta^\star}
         {(\beta-1)(r_\star-r_j)},
\end{equation}
and $\pi_\beta(\tau)=\pi_\beta^\infty$ for $\tau\geq \tau_\star(\beta)$.

\noindent
$\bullet$ If $\A_\star\ne\A$ and $\beta\le1$, then $\mathcal S_\beta(\tau)=\A$ at every finite $\tau$, and the limit is attained only as $\tau\to\infty$.

For $\beta>0$, the limit is the unique minimum-divergence reward-optimal policy:
\begin{equation}\label{eq:limit-projection}
  \pi_\beta^\infty
  =\argmin_{\pi\in\calM_{r_\star}}\rmD_\beta(\pi\|\pi^0).
\end{equation}
For $\beta\le0$ and $\A_\star\ne\A$, $\rmD_\beta(\pi\|\pi^0)=+\infty$ for every $\pi\in\calM_{r_\star}$.
\end{lemma}

\begin{proof}

\textbf{We firstly prove \eqref{eq:limit-normalizer}.}
Because $r_i\le r_\star$ for every $i$, so $\calM_{r_\star}=\{\pi\in\DeltaK:\supp(\pi)\subseteq\A_\star\}.$
For $\beta\ne1$, denote $\vartheta=\beta-1$ and define
\begin{equation*}
  G_\beta(a)=\sum_{i\in\A_\star}\Big[(\pi_i^0)^\vartheta+\vartheta a\Big]^{1/\vartheta}.
\end{equation*}
Its maximal domain with $a\ge0$ is $[0,\infty)$ when $\vartheta>0$, and $[0,\bar a_\beta)$ when $\vartheta<0$, where $\bar a_\beta=\min_{i\in\A_\star}\frac{(\pi_i^0)^\vartheta}{-\vartheta}.$
On either domain,
\begin{equation*}
  G_\beta^\prime(a)
  =\sum_{i\in\A_\star}
    \left[(\pi_i^0)^\vartheta+\vartheta a\right]^{1/\vartheta-1}>0.
\end{equation*}
Moreover, $G_\beta(0)=\pi^0(\A_\star)\le 1$, and $G_\beta(a)$ tends to $+\infty$ at the right endpoint of its domain.
Hence, by the continuity of $G_\beta(a)$, \eqref{eq:limit-normalizer} has a unique solution.

If $\A_\star=\A$, then $J(\pi)=r_\star$ on $\DeltaK$, so \eqref{eq:beta-projection-path} uniquely selects $\pi^0$ for every $\tau$. 
In the following dicusions, we assume $\A_\star\ne\A$.

\textbf{We then prove \eqref{eq:beta-limit}}
$\bullet$ First suppose $\beta>1$ and set $\vartheta=\beta-1>0$.  Consider the candidate normalizer
\begin{equation*}
  \bar\nu_\beta(\tau)=\tau r_\star-a_\beta^\star.
\end{equation*}
With this choice, the close-form solution in \eqref{eq:beta-closed-form-branches} is 
\begin{equation*}
    (\pi_i^0)^\vartheta+\vartheta a_\beta^\star  \quad\mbox{for } i\in\A_\star
    \quad \mbox{and}\quad
    B_j(\tau)=(\pi_j^0)^\vartheta+\vartheta a_\beta^\star
        -\vartheta\tau(r_\star-r_j)
        \quad\mbox{for } j\notin\A_\star.
\end{equation*}
where  $B_j(\tau)\leq 0$ when $\tau\ge\tau_\star(\beta)$.  
For such $\tau$, the positive-part branch and \eqref{eq:limit-normalizer} show that $\bar\nu_\beta(\tau)$ normalizes the policy, and uniqueness in Lemma~\ref{lem:beta-closed-form} gives $\pi_\beta(\tau)=\pi_\beta^\infty$. 
Conversely, if $\tau<\tau_\star(\beta)$, equality with $\pi_\beta^\infty$ would force the same normalizer on $\A_\star$, while some $B_j(\tau)>0$ would give positive suboptimal mass.  Thus $\tau_\star(\beta)$ is the first attainment time and~\eqref{eq:beta-limit} holds in this regime.

$\bullet$  At $\beta=1$, rewrite \eqref{eq:beta-kl-path} as
\begin{equation*}
  \pi_{1,i}(\tau)
  =\frac{\pi_i^0e^{-\tau(r_\star-r_i)}}
         {\sum_k\pi_k^0e^{-\tau(r_\star-r_k)}}.
\end{equation*}
Letting $\tau\to\infty$ gives the KL branch of
\eqref{eq:beta-limit}.  Every coordinate is positive at finite $\tau$, so the limit cannot be attained at finite time.

$\bullet$  It remains to consider $\beta<1$.  Set $\vartheta=\beta-1<0$.  The closed-form solution in~\eqref{eq:beta-closed-form-branches} is strictly positive, so $\mathcal S_\beta(\tau)=\A$ at every finite $\tau$.  Define
\begin{equation*}
  \Delta_\beta(\tau)
  =\vartheta\bigl(\tau r_\star-\nu_\beta(\tau)\bigr).
\end{equation*}
The KKT equations of the regularized projection path in~\eqref{eq:beta-projection-path} give
\begin{align*}
    \begin{cases}
        \pi_{\beta,i}(\tau)^\vartheta
            =(\pi_i^0)^\vartheta+\Delta_\beta(\tau),
            \;i\in\A_\star,\\
        \pi_{\beta,j}(\tau)^\vartheta
              =(\pi_j^0)^\vartheta
                +\vartheta\tau(r_j-r_\star)+\Delta_\beta(\tau),
                \;j\notin\A_\star.
    \end{cases}
\end{align*}
Because $\beta<1$ gives full support at every finite $\tau$, \eqref{eq:normalizer-slope} applies. Therefore,
\begin{equation*}
  \dot\Delta_\beta(\tau)
  =\vartheta\bigl(r_\star-\dot\nu_\beta(\tau)\bigr)
  =\vartheta\bigl(r_\star-b_\beta(\pi_\beta(\tau))\bigr)<0.
\end{equation*}
The strict inequality follows because the finite-time policy has positive suboptimal mass.  Moreover,
\begin{equation*}
  \sum_{i\in\A_\star}
  \left[(\pi_i^0)^\vartheta+\Delta_\beta(\tau)\right]^{1/\vartheta}
  <1
  =\sum_{i\in\A_\star}
  \left[(\pi_i^0)^\vartheta
        +\vartheta a_\beta^\star\right]^{1/\vartheta}.
\end{equation*}
The displayed sum is strictly decreasing in its common additive argument, so $\Delta_\beta(\tau)>\vartheta a_\beta^\star$.  
Thus, $\Delta_\beta(\tau)$ is decreasing and bounded below, and has a finite limit $\Delta_\infty$.  
For $j\notin\A_\star$, $\vartheta\tau(r_j-r_\star)\to+\infty$, so
$\pi_{\beta,j}(\tau)\to 0$.
Because the suboptimal mass vanishes, passing to the limit in
$\sum_{k\in\A}\pi_{\beta,k}(\tau)=1$ gives
\begin{equation*}
  1
  =\sum_{i\in\A_\star}
    \left[(\pi_i^0)^\vartheta+\Delta_\infty\right]^{1/\vartheta}.
\end{equation*}
Comparing this identity with \eqref{eq:limit-normalizer} and using uniqueness of its level-one solution yields $\Delta_\infty=\vartheta a_\beta^\star$.
This proves~\eqref{eq:beta-limit}.
The path has full support at every finite time so the limit is attained only as $\tau\to\infty$.

\textbf{Lastly, we prove \eqref{eq:limit-projection}}
The preceding arguments establish the limit and when it is attained. We now further characterize its variational meaning.

For $\beta>0$, consider the restriction of $\rmD_\beta(\cdot\|\pi^0)$ to the relative interior of $\calM_{r_\star}$. Differentiating the divergence with respect to its first argument gives, for every $i\in\A_\star$,
\begin{equation*}
  \left.
  \frac{\partial}{\partial\pi_i}
  \rmD_\beta(\pi\|\pi^0)
  \right|_{\pi=\pi_\beta^\infty}
  =
  \begin{cases}
    \displaystyle
    \frac{(\pi_{\beta,i}^\infty)^{\beta-1}
          -(\pi_i^0)^{\beta-1}}{\beta-1}
    =a_\beta^\star,
      &\beta\ne1,\\[2ex]
    \displaystyle
    \log\frac{\pi_{1,i}^\infty}{\pi_i^0}
    =-\log\pi^0(\A_\star),
      &\beta=1.
  \end{cases}
\end{equation*}
Thus there exists a scalar $c_\beta$, independent of $i$, such that
\begin{equation*}
  \left.
  \frac{\partial}{\partial\pi_i}
  \rmD_\beta(\pi\|\pi^0)
  \right|_{\pi=\pi_\beta^\infty}
  =c_\beta,
  \qquad i\in\A_\star.
\end{equation*}

The tangent space of the optimal face is
\begin{equation*}
  \calM_{r_\star}^\perp
  =
  \bigg\{
    v\in\bbR^K:
    v_j=0\ \text{for }j\notin\A_\star,\quad
    \sum_{i\in\A_\star}v_i=0
  \bigg\}.
\end{equation*}
Therefore, for every feasible tangent direction $v\in \calM_{r_\star}^\perp$,
\begin{align*}
  \rmD_\beta'(\pi_\beta^\infty\|\pi^0;v)
  &=
  \sum_{i\in\A_\star}
  \left.
  \frac{\partial\rmD_\beta(\pi\|\pi^0)}
       {\partial\pi_i}
  \right|_{\pi=\pi_\beta^\infty}v_i\\
  &=
  c_\beta\sum_{i\in\A_\star}v_i
  =0.
\end{align*}
Hence $\pi_\beta^\infty$ satisfies the first-order optimality condition on $\calM_{r_\star}$. Since $\rmD_\beta(\cdot\|\pi^0)$ is strictly convex on this face for $\beta>0$, $\pi_\beta^\infty$ is its unique minimizer.

For $\beta\le 0$, every policy supported on $\calM_{r_\star}$ has a zero coordinate against the full-support reference $\pi^0$, and therefore has infinite divergence. 
\end{proof}

\subsection{Gradient of GRPO}\label{app:grpo_gradient_flow}
In the gradient flow analysis, the update is small at each step, i.e., the learning $\eta\to 0$. Therefore, the importance ratio $w_{t,g}\to 1$ and the objective function in~\eqref{equ:grpo_bandit_reward} can be simplified as 
$\whatJ_t(z)=
\frac{1}{G}\sum_{g=1}^G
w_{t,g}(z){A_{t,g}}$.
Hence, the gradient estimator ${\hxi_t}$ and the population mean-centered score gradient $\xi(z)$ are given respectively by
\begin{align}\label{eq:finite-standard-estimator}
  {\hxi_t}
  =\frac{1}{G}\sum_{g=1}^G
  (r_{a_{t,g}}-{\widehat b_t})\nabla_z\log \pi_{a_{t,g}}{(z)\big|_{z=z_t}}
  \mbox{ and }\;
   \xi(z)=\E_{a\sim \pi(z)}\big[(r_a-{\Jtab}(\pi(z)))\nabla_z\log \pi_a(z)\big].
\end{align}

We show in Lemma~\ref{lem:grad_grpo}  that the expected finite-group gradient estimator ${\E}[{\hxi_t}]$ has exactly the population direction $\xi(z)$, up to a positive common factor. 
\begin{lemma}[Gradient of GRPO]\label{lem:grad_grpo}
For every action $i$,
\begin{align}\label{eq:population-component}
  \xi_i(z)={\pi_i(z)}(r_i-{\Jtab}(\pi(z))).
\end{align}
Moreover, for deterministic rewards and $G\ge2$, the expected finite-group GRPO direction satisfies
\begin{align}\label{eq:finite-standard-expectation}
  \E[{\hxi_{t,i}}]
  =\frac{G-1}{G}{\pi_{t,i}}(r_i-{\Jtab}({\pi_t}))
  =\frac{G-1}{G}\xi_i({z_t}).
\end{align}
\end{lemma}
\begin{proof}[Proof of Lemma~\ref{lem:grad_grpo}]
We suppress the notation $z$ in the policy parameterization to have a cleaner presentation in the proof.
We first note that the score function for the softmax policy satisfies
\begin{align}\label{eq:score}
    \frac{\partial}{\partial z_i}\log \pi_a
    ={\indic}\{a=i\}-\pi_i.
\end{align}
Therefore, the gradient of the expected reward becomes
\begin{align}
    \xi_i
    &=\sum_a \pi_a(r_a-{\Jtab}(\pi))({\indic}\{a=i\}{-\pi_i})
    \\
    &={\pi_i}(r_i-{\Jtab}(\pi))-{\pi_i}\sum_a \pi_a(r_a-{\Jtab}(\pi))
    \\
    &={\pi_i}(r_i-{\Jtab}(\pi)),
\end{align}
where ${\pi_i}\sum_a \pi_a(r_a-{\Jtab}(\pi))=0$ by the definition of ${\Jtab}(\pi)$.

For $i\in[K]$, denote ${N_{t,i}}=\sum_g{\indic}\{a_{t,g}=i\}$.  
From \eqref{eq:finite-standard-estimator}, we have
\begin{align}
    {\hxi_{t,i}}&=\frac{1}{G}\sum_{g=1}^G (r_{a_{t,g}}-{\widehat b_t})(\nabla_z\log \pi_{a_{t,g}})_i
    \\
    &
    =\frac{1}{G}\sum_{g=1}^G (r_{a_{t,g}}-{\widehat b_t})({\indic}\{a_{t,g}=i\}-\pi_i)
    \\
    &
    =\frac{{N_{t,i}}}{G}(r_i-{\widehat b_t})
\end{align}
Because ${\E}\big[\frac{{N_{t,i}}}{G}\big]=\pi_i$ and 
\begin{align}
{\E}\big[\frac{{N_{t,i}}}{G}{\widehat b_t}\big]
&=\frac{1}{G^2}
  \sum_{g=1}^G\sum_{{g'}=1}^G
  {\E}[{\indic}\{a_{t,g}=i\}r_{a_{t,{g'}}}]\\
&=\frac{1}{G^2}
  \big(G\pi_i r_i+G(G-1)\pi_i {\Jtab}(\pi)\big)\\
&=\frac{1}{G} \pi_ir_i+\frac{G-1}{G}\pi_i {\Jtab}(\pi),
\end{align}
therefore, we have 
\begin{align}
    {\E}[{\hxi_{t,i}}]
    =\pi_i r_i - \frac{1}{G} \pi_ir_i-\frac{G-1}{G}\pi_i {\Jtab}(\pi)
    =\frac{G-1}{G}\xi_i.
\end{align}

\end{proof}

\subsection{Convergence to the Expected-flow}

\begin{theorem}[Convergence to the expected-flow]\label{thm:sampled-expected-beta-flow}
Fix $\beta\in\bbR$ and an interior policy $\pi$, and suppose $\pi_{\min}=\min_i \pi_i>0$ and $\max_i|r_i|\le R$.  {For each $G\in\bbN$, draw $a_1,\ldots,a_G\overset{\mathrm{i.i.d.}}{\sim}\pi$ and define $N_i^{(G)}=\sum_{g=1}^G\indic\{a_g=i\}$, $\widehat\pi_i^{(G)}=N_i^{(G)}/G$, and $\widehat{\mathcal S}^{(G)}=\{i:\widehat\pi_i^{(G)}>0\}$. Set}
$$
{\widehat b_\beta^{(G)}=\frac{\sum_{i\in\widehat{\mathcal S}^{(G)}}(\widehat\pi_i^{(G)})^{2-\beta}r_i}{\sum_{i\in\widehat{\mathcal S}^{(G)}}(\widehat\pi_i^{(G)})^{2-\beta}},\qquad
\widehat g_{\beta,i}^{(G)}=\begin{cases}(\widehat\pi_i^{(G)})^{1-\beta}(r_i-\widehat b_\beta^{(G)}),&i\in\widehat{\mathcal S}^{(G)},\\0,&i\notin\widehat{\mathcal S}^{(G)}.\end{cases}}
$$
Write $x_+=\max\{x,0\}$. Define
\begin{equation}\label{eq:population-beta-directions}
  {g_{\beta,i}}(\pi)=\pi_i^{\,1-\beta}(r_i-b_\beta(\pi)),
  \qquad
  {\fbeta}(\pi)=F(\pi){\gbeta}(\pi),
\end{equation}
where $F({\pi})=\diag({\pi})-{\pi}{\pi}^\top$.
Then ${\widehat g_\beta^{(G)}}\to{\gbeta(\pi)}$ almost surely and {$\E\|\widehat g_\beta^{(G)}-\gbeta(\pi)\|_\infty\to0$}.  In particular, there are constants ${C_{\mathrm{err}},c_{\mathrm{tail}}}>0$, depending only on
$(K,\beta,R,\pi_{\min})$, such that
\begin{align}
  \left\|\E[{\widehat g_\beta^{(G)}}]-{\gbeta(\pi)}\right\|_\infty
  &\le {C_{\mathrm{err}}} G^{-1/2}+{C_{\mathrm{err}}} {G^{(\beta-1)_+}}e^{-{c_{\mathrm{tail}}}G},
  \label{eq:expected-logit-error}\\
  \left\|F(\pi)\E[{\widehat g_\beta^{(G)}}]-{\fbeta(\pi)}\right\|_\infty
  &\le {C_{\mathrm{err}}} G^{-1/2}+{C_{\mathrm{err}}} {G^{(\beta-1)_+}}e^{-{c_{\mathrm{tail}}}G}.
  \label{eq:expected-policy-error}
\end{align}
Consequently, for a sufficiently small learning rate $\eta$
\begin{equation}
  \E\!\left[\pi(z+\eta{\widehat g_\beta^{(G)}})-\pi(z)\right]
  =\eta {\fbeta}(\pi)
   +O\!\left(\eta G^{-1/2}
      +\eta {G^{(\beta-1)_+}}e^{-{c_{\mathrm{tail}}}G}+\eta^2\right).
  \label{eq:sampled-one-step-flow}
\end{equation}
Hence the limits $G\to\infty$ and then $\eta\downarrow0$ recover the projection flow \eqref{eq:beta-policy-flow} on every compact interior portion of the path.
\end{theorem}

\begin{proof}[Proof of Theorem~\ref{thm:sampled-expected-beta-flow}]
For the almost-sure assertion, note that the samples are i.i.d., i.e., $a_1,a_2,\ldots\overset{\iid}{\sim} \pi$. For a given $G\in\bbN$, we denote
\begin{equation*}
  {N_i^{(G)}}=\sum_{g=1}^G{\indic}\{a_g=i\},
  \qquad
  {\widehat{\pi}_i^{(G)}}=\frac{{N_i^{(G)}}}G.
\end{equation*}
The strong law of large numbers gives ${\widehat\pi_i^{(G)}}\to \pi_i$  almost surely for all $i\in[K]$ simultaneously.  In particular, because $\pi_i>0$, almost every sample sequence has a random $G_0$ such that ${\widehat\pi_i^{(G)}}\ge \pi_i/2>0$ for every $i$ and every $G\ge G_0$. 
We further set
\begin{equation*}
  \alpha=2-\beta,
  \qquad
  {Z_\alpha(}{\psi}{)}=\sum_{j=1}^K{\psi_j}^\alpha,
  \qquad
  {b_\beta(}{\psi}{)}=\frac{\sum_{j=1}^K{\psi_j}^\alpha r_j}{{Z_\alpha(}{\psi}{)}},
  \qquad
  {g_{\beta,i}(}{\psi}{)}={\psi_i}^{1-\beta}\bigl(r_i-{b_\beta(}{\psi}{)}\bigr)
\end{equation*}
in the interior of the probability simplex.  
When all actions are observed, ${\widehat b_\beta^{(G)}}={b_\beta(\widehat\pi^{(G)})}$ and ${\widehat g_\beta^{(G)}}={g_\beta(\widehat\pi^{(G)})}$, whereas ${\text{the population quantities are }}{b_\beta(\pi)}$ and ${g_\beta(\pi)}$.  
These maps are continuous in the interior of the probability simplex.
Therefore, ${\widehat g_\beta^{(G)}}\to {g_\beta(\pi)}$ almost surely.

We then prove the bias bound and $L^1$ convergence. Denote the good event
\begin{equation*}
  {\mathcal E_G}=\Big\{{\widehat\pi_i^{(G)}}\ge\frac{\pi_i}{2}\text{ for all }i\Big\},
  \qquad
  {\underline\pi}=\frac{1}{2}\pi_{\min}.
\end{equation*}
On ${\mathcal E_G}$, both $\pi$ and ${\widehat\pi^{(G)}}$ belong to the convex compact set
\begin{equation*}
  {\Delta_K(\underline\pi)}=\{{\psi}\in\Delta_K:{\psi_i}\ge {\underline\pi}\text{ for every }i\}.
\end{equation*}
For ${\psi}\in{\Delta_K(\underline\pi)}$, the baseline is a convex combination of the rewards, so $|{b_\beta(}{\psi}{)}|\le R$, and
\begin{equation*}
  {Z_\alpha(}{\psi}{)}\ge K {\underline\pi}^{\alpha_+}>0.
\end{equation*}
Direct differentiation gives, for $i,{n}\in[K]$,
\begin{align}\label{equ:BT_pd}
  \frac{\partial {b_\beta}}{\partial {\psi_n}}({\psi})
  &=\frac{\alpha {\psi_n}^{\alpha-1}
      \bigl(r_{{n}}-{b_\beta(}{\psi}{)}\bigr)}{{Z_\alpha(}{\psi}{)}},\\
  \frac{\partial {g_{\beta,i}}}{\partial {\psi_n}}({\psi})
  &=(1-\beta){\indic}\{i={n}\}{\psi_i}^{-\beta}
      \bigl(r_i-{b_\beta(}{\psi}{)}\bigr)
    -{\psi_i}^{1-\beta}\frac{\partial {b_\beta}}{\partial {\psi_n}}({\psi}).
\end{align}
For ${\kappa}\in\bbR$, $\sup_{{\underline\pi}\le {\varrho}\le 1}{\varrho}^{{\kappa}}={\underline\pi}^{\min\{{\kappa},0\}}$.  Consequently, combining~\eqref{equ:BT_pd} and $|r_i-{b_\beta(}{\psi}{)}|\le2R$, we have
\begin{align*}
  \left|\frac{\partial {b_\beta}}{\partial {\psi_n}}({\psi})\right|
  &\le
  \frac{2R|\alpha|}{K {\underline\pi}^{\alpha_+}}
       {\underline\pi}^{\min\{\alpha-1,0\}},\\
  \left|\frac{\partial {g_{\beta,i}}}{\partial {\psi_n}}({\psi})\right|
  &\le
  2R|1-\beta|{\underline\pi}^{\min\{-\beta,0\}}
  +{\underline\pi}^{\min\{1-\beta,0\}}
   \frac{2R|\alpha|}{K {\underline\pi}^{\alpha_+}}
       {\underline\pi}^{\min\{\alpha-1,0\}}.
\end{align*}
Thus there is a finite constant ${L_{\mathrm{loc}}}={L_{\mathrm{loc}}(K,\beta,R,\pi_{\min})}$ such that the mean-value theorem on ${\Delta_K(\underline\pi)}$ yields
\begin{equation}\label{eq:empirical-good-event-lipschitz}
  \|{g_\beta(}{\psi}{)}-{g_\beta(\pi)}\|_\infty\le {L_{\mathrm{loc}}}\|{\psi}-\pi\|_1,
  \qquad {\psi}\in{\Delta_K(\underline\pi)}.
\end{equation}

The multinomial variances and Cauchy--Schwarz give
\begin{align*}
  {\E}\|{\widehat\pi^{(G)}}-\pi\|_1 
  \le
    \sum_{i=1}^K \sqrt{{\E}({\widehat\pi_i^{(G)}}-\pi_i)^2}
    =
    \frac{1}{\sqrt G}
        \sum_{i=1}^K\sqrt{\pi_i(1-\pi_i)}
        \le\sqrt{\frac{K}{G}}.
\end{align*}
Therefore \eqref{eq:empirical-good-event-lipschitz} implies
\begin{equation}\label{eq:empirical-good-event-error}
  {\E}\big[
    \|{\widehat g_\beta^{(G)}}-{g_\beta(\pi)}\|_\infty{\indic}\{{\mathcal E_G}\}
  \big]
  \le {L_{\mathrm{loc}}}\sqrt{\frac KG}.
\end{equation}

It remains to control the event on which the empirical policy approaches a face of the simplex.  Since ${N_i^{(G)}}$ is binomial with mean $G\pi_i$, the multiplicative Chernoff inequality gives
\begin{equation*}
  \bbP\Big({N_i^{(G)}}<\frac12G\pi_i\Big) 
  \le
  \exp\Big(-\frac18G\pi_i\Big).
\end{equation*}
A union bound hence yields
\begin{equation}\label{eq:empirical-bad-event-probability}
  \bbP\big({\mathcal E_G^c}\big)
  \le 
  K\exp\Big(-\frac18G\pi_{\min}\Big).
\end{equation}
On ${\mathcal E_G^c}$, the empirical baseline is a convex combination of the observed rewards, because its weights $(\widehat\pi_i^{(G)}){2-\beta}$ are strictly positive on the empirical support. Hence $|{\widehat b_\beta^{(G)}}|\le R$.  Moreover, every observed empirical mass is at least $1/G$, and every unobserved coordinate of ${\widehat g_\beta^{(G)}}$ is zero.  This indicates that
\begin{equation}\label{eq:empirical-direction-envelope}
  \|{\widehat g_\beta^{(G)}}\|_\infty
  \le
  2R G^{(\beta-1)_+}.
\end{equation}
The population direction satisfies the fixed bound
\begin{equation*}
  \|{g_\beta(\pi)}\|_\infty
  \le
  2R \pi_{\min}^{-(\beta-1)_+}.
\end{equation*}
Combining these two bounds with~\eqref{eq:empirical-bad-event-probability}, and using $G\ge1$, gives
\begin{equation}\label{eq:empirical-bad-event-error}
  {\E}\big[
    \|{\widehat g_\beta^{(G)}}-{g_\beta(\pi)}\|_\infty{\indic}\{{\mathcal E_G^c}\}
  \big]
  \le {C_{\mathrm{err}}} G^{(\beta-1)_+}e^{-{c_{\mathrm{tail}}}G},
  \qquad {c_{\mathrm{tail}}}=\frac18\pi_{\min},
\end{equation}
where ${C_{\mathrm{err}}}={C_{\mathrm{err}}(K,\beta,R,\pi_{\min})}$. Combining \eqref{eq:empirical-good-event-error} and~\eqref{eq:empirical-bad-event-error}, we get 
\begin{equation}\label{eq:empirical-L1-error}
  {\E}\|{\widehat g_\beta^{(G)}}-{g_\beta(\pi)}\|_\infty
  \le
  {C_{\mathrm{err}}} G^{-1/2}+{C_{\mathrm{err}}} G^{(\beta-1)_+}e^{-{c_{\mathrm{tail}}}G}.
\end{equation}
The right-hand side tends to zero for every fixed $\beta\in\bbR$, proving the $L^1$ convergence.  ${\|\E X\|_\infty\le\E\|X\|_\infty}$ gives~\eqref{eq:expected-logit-error}.

Because $F(\pi)$ is deterministic,
\begin{equation*}
  \big\|F(\pi){\Delta z}\big\|_\infty
  =
  \max_i \pi_i\Big|{\Delta z_i}-\sum_j\pi_j{\Delta z_j}\Big|
  \le2\|{\Delta z}\|_\infty.
\end{equation*}
Furthermore, the definition of $b_\beta(\pi)$ gives $\pi^\top {g_\beta(\pi)}=0$, and therefore
\begin{equation*}
  F(\pi){g_\beta(\pi)}
  =\diag(\pi){g_\beta(\pi)}
  =\big(\pi_i^{2-\beta}(r_i-{b_\beta(\pi)})\big)_{i=1}^K
  ={f_\beta(\pi)}.
\end{equation*}
Applying~\eqref{eq:expected-logit-error} proves~\eqref{eq:expected-policy-error}.

Finally, we convert the logit-direction estimate into a one-step policy estimate.  Recall $\pi(z)=\softmax(z)$ and the first derivative of its $i$-th coordinate is
\begin{equation}\label{eq:softmax-first-derivative}
  \frac{\partial \pi_i}{\partial z_j}(z)
  =\pi_i(z)\big({\indic}\{i=j\}-\pi_j(z)\big),
  \qquad
  \nabla_z\pi(z)=\diag(\pi)-\pi\pi^\top=F(\pi).
\end{equation}
Differentiating once more gives the explicit Hessian entries
\begin{align}
  \frac{\partial^2 \pi_i}{\partial z_j\partial z_{{n}}}(z)
  & =\pi_i(z)\big({\indic}\{i={n}\}-\pi_{{n}}(z)\big)
      \big({\indic}\{i=j\}-\pi_j(z)\big) \\
  &\quad
    -\pi_i(z)\pi_j(z)\big({\indic}\{j={n}\}-\pi_{{n}}(z)\big).
  \label{eq:softmax-second-derivative}
\end{align}
As the softmax probability lies in $[0,1]$, and $|{\indic}\{i=j\}-{\pi_j(z)}|\le1$, hence, 
\begin{equation}\label{eq:softmax-hessian-entry-bound}
  \bigg|
    \frac{\partial^2 \pi_i}{\partial z_j\partial z_{{n}}}(z)
  \bigg|\le2
  \qquad
  \mbox{for all }i,j,{n}\mbox{ and all }z\in\bbR^K.
\end{equation}

We apply Taylor's theorem with integral remainder to the function ${\vartheta_i(\omega)}=\pi_i(z+{\omega\Delta z})$.  Since
\begin{equation*}
  {\vartheta_i'(0)}=\nabla \pi_i(z)^\top {\Delta z},
  \qquad
  {\vartheta_i''(\omega)}={\Delta z}^\top\nabla^2\pi_i(z+{\omega\Delta z}){\Delta z},
\end{equation*}
we have the exact identity
\begin{equation*}
  \pi_i(z+{\Delta z})-\pi_i(z)-\nabla \pi_i(z)^\top {\Delta z}
  =\int_0^1(1-{\omega})
    {\Delta z}^\top\nabla^2\pi_i(z+{\omega\Delta z}){\Delta z}\,d{\omega}.
\end{equation*}
By \eqref{eq:softmax-hessian-entry-bound},
\begin{align*}
  \big|{\Delta z}^\top\nabla^2\pi_i(z+{\omega\Delta z}){\Delta z}\big|
    \le 2\sum_{j=1}^K\sum_{{n}=1}^K|{\Delta z_j}||{\Delta z_n}|
    = 2\|{\Delta z}\|_1^2
    \le 2K\|{\Delta z}\|_2^2.
\end{align*}
Because $\int_0^1(1-{\omega})\,d{\omega}=1/2$, taking the maximum over $i$ proves the uniform bound
\begin{equation}\label{eq:softmax-uniform-taylor}
  \|\pi(z+{\Delta z})-\pi(z)-F(\pi(z)){\Delta z}\|_\infty \le  K\|{\Delta z}\|_2^2.  
\end{equation}
The same good/bad-event split also supplies the moment needed to average this remainder.  On ${\mathcal E_G}$, ${\widehat\pi_i^{(G)}}\geq {\underline\pi}$ for all $i\in[K]$, so 
\begin{equation*}
  \|{\widehat g_\beta^{(G)}}\|_\infty
  \le2R {\underline\pi}^{\min\{1-\beta,0\}},
\end{equation*}
whereas \eqref{eq:empirical-direction-envelope} holds on
${\mathcal E_G^c}$.  Thus
\begin{align*}
  \E\|{\widehat g_\beta^{(G)}}\|_2^2
  \le
  4KR^2{\underline\pi}^{2\min\{1-\beta,0\}}
    +4K^2R^2G^{2(\beta-1)_+}e^{-{c_{\mathrm{tail}}}G}
    \le {C_{\mathrm{err}}},
\end{align*}
because a polynomial times $e^{-{c_{\mathrm{tail}}}G}$ is bounded.  
Taking the logit update ${\Delta z}=\eta{\widehat g_\beta^{(G)}}$ in~\eqref{eq:softmax-uniform-taylor}, taking expectations, and then using \eqref{eq:expected-policy-error} gives
\begin{align*}
  {\E}[{\softmax}(z+\eta{\widehat g_\beta^{(G)}})-{\softmax}(z)]
  &=\eta F({\pi})\E[{\widehat g_\beta^{(G)}}]+O(\eta^2)
  \\
  &=\eta {f_\beta(\pi)}
    +O\big(\eta G^{-1/2}
      +\eta G^{(\beta-1)_+}e^{-{c_{\mathrm{tail}}}G}+\eta^2\big),
\end{align*}
which proves~\eqref{eq:sampled-one-step-flow}. 
If $\pi$ ranges over a compact subset of the simplex interior, then $\pi_{\min}$ has a common positive lower bound, so every constant above can be chosen uniformly.  Dividing the last display by $\eta$, then taking $G\to\infty$ and $\eta\downarrow0$, proves the final claim.
\end{proof}

\end{document}